\pdfoutput=1
\documentclass[10pt,twocolumn,letterpaper]{article}
\usepackage[T1]{fontenc}
\usepackage{upquote}
\usepackage[pagenumbers]{cvpr}
\usepackage{tabularx,multirow,array,booktabs,amsmath,amssymb,graphicx,capt-of,xcolor}
\usepackage{enumitem}
\usepackage[protrusion=true,expansion=false]{microtype}
\DeclareRobustCommand{\texttt}[1]{{\ttfamily\frenchspacing\fontdimen3\font=0pt\fontdimen4\font=0pt\relax#1}}
\usepackage{tikz}
\usetikzlibrary{positioning,arrows.meta,fit,backgrounds,calc}
\definecolor{cvprblue}{rgb}{0.21,0.49,0.74}
\usepackage[pagebackref,breaklinks,colorlinks,allcolors=cvprblue]{hyperref}
\usepackage[capitalize]{cleveref}
\def\confName{CVPR}
\def\confYear{2027}
\newcommand{\Lcon}{\mathcal{L}_{\mathrm{con}}}
\newcommand{\Lrel}{\mathcal{L}_{\mathrm{rel}}}
\newcommand{\Lanc}{\mathcal{L}_{\mathrm{anc}}}

\newcommand{\MiniAll}{60.8}

\newcommand{\EGpubAll}{57.3}
\newcommand{\EGoursAll}{52.8}

\newcommand{\DpubIND}{+7.1}
\newcommand{\DpubOOD}{$-$1.0}
\newcommand{\DpubCLS}{+8.0}
\newcommand{\DpubQA}{+5.6}
\newcommand{\DpubRET}{+0.3}
\newcommand{\DpubGD}{$-$3.3}
\newcommand{\DpubAll}{+3.5}
\newcommand{\StrictMini}{60.9}
\newcommand{\StrictPub}{61.1}
\newcommand{\DstrictOOD}{$-$0.2}

\newcommand{\DpubOODCI}{[$-$3.1, +1.4]}

\newcommand{\DoursLF}{+8.0}
\newcommand{\DoursLFlo}{+5.1}
\newcommand{\DoursLFhi}{+11.3}
\newcommand{\DoursLFwins}{29}
\newcommand{\DoursOODLF}{+2.9}
\newcommand{\EGqAll}{51.0}
\newcommand{\EGbfOneFourty}{51.4}

\newcommand{\EGqVsBfONE}{$-$0.40}
\newcommand{\EGqVsBfONECI}{[$-$0.7, $-$0.1]}
\newcommand{\BfBudgetTok}{$-$1.36}
\newcommand{\BfBudgetTokCI}{[$-$1.6, $-$1.1]}
\newcommand{\LiteRtVsBftfd}{$-$1.76}
\newcommand{\LiteRtVsBftfdCI}{[$-$2.1, $-$1.4]}
\newcommand{\MiniVsLiteRTdp}{+7.7}
\newcommand{\MiniVsLiteRTdpCI}{[+7.3, +8.2]}
\newcommand{\MiniVsJinadp}{+18.6}
\newcommand{\MiniVsJinadpCI}{[+18.1, +19.1]}
\newcommand{\JsmallAll}{42.2}
\newcommand{\DvsVLM}{4.1}
\newcommand{\EGgapTasks}{SUN397 +20.4, CIRR +13.9, EDIS +13.2, N24News +12.4}
\newcommand{\EGgapRest}{3.4}
\newcommand{\Jnanoall}{32.4}
\newcommand{\EGqSizeMB}{387.7}
\newcommand{\LFremoved}{2{,}402}
\newcommand{\LFpct}{6.7}
\newcommand{\EvalImgIndex}{80{,}784}
\newcommand{\DtopA}{N24News}
\newcommand{\DtopAv}{+32.8}
\newcommand{\DtopB}{ChartQA}
\newcommand{\DtopBv}{+21.1}
\newcommand{\DtopC}{VOC2007}
\newcommand{\DtopCv}{+18.5}
\newcommand{\Dnlow}{14}
\newcommand{\Dworst}{CIRR}
\newcommand{\Dworstv}{$-$11.3}
\newcommand{\MiniSizeMB}{196.2}
\newcommand{\MiniSizeBytes}{196{,}154{,}008}
\newcommand{\MiniPkgMB}{228.5}
\newcommand{\MiniVsLiteRT}{51}
\newcommand{\AblSTwoD}{$-$0.43}
\newcommand{\AblMiniD}{+0.63}
\newcommand{\AblMiniLo}{+0.36}
\newcommand{\AblMiniHi}{+0.88}
\newcommand{\AblInitD}{+0.20}
\newcommand{\AblInitWord}{level with stage~1}
\newcommand{\TMiniTask}{57.8}
\newcommand{\TMiniType}{50.7}
\newcommand{\TMiniRet}{60.4}
\newcommand{\TEGTask}{60.5}
\newcommand{\TEGType}{52.8}
\newcommand{\TEGRet}{60.5}
\newcommand{\TDiffTask}{$-$2.7}
\newcommand{\TDiffTaskAbs}{2.7}
\newcommand{\TDiffType}{$-$2.1}
\newcommand{\TDiffRet}{$-$0.1}
\newcommand{\TRetWord}{on par with it}
\newcommand{\TEGLBTask}{60.52}
\newcommand{\TEGAllTask}{60.50}
\newcommand{\TDiffCI}{[$-$3.7, $-$1.8]}
\newcommand{\TTypeWorstA}{classification}
\newcommand{\TTypeWorstAv}{$-$5.0}
\newcommand{\TTypeWorstB}{bitext mining}
\newcommand{\TTypeWorstBv}{$-$4.6}
\newcommand{\TTypeBestA}{instruction reranking}
\newcommand{\TTypeBestAv}{+0.7}
\newcommand{\TTypeBestB}{clustering}
\newcommand{\TTypeBestBv}{+0.1}
\newcommand{\TFnitems}{5{,}251}
\newcommand{\TFntasks}{34}
\newcommand{\EffText}{Serving the packed codes directly lowers the peak GPU memory of a text query from 0.91 to 0.27\,GB (3.3$\times$). Our de-quantizing kernels are not yet tuned, however: they are 1.3$\times$ slower than bf16 for single text queries and 4.6$\times$ for batches of 32, so the packed path currently trades speed for storage and memory; tuned low-bit kernels are left for future work (\cref{sec:conclusion}). On CPU, MINI in bf16 encodes an image query faster than the official LiteRT release (280 vs.\ 479\,ms at the same 126 visual tokens), whereas LiteRT's specialised runtime is faster on text (25.7 vs.\ 51.4\,ms). The packed runtime reproduces the evaluated embeddings to a mean cosine of 0.99993 (minimum 0.9982) over 1{,}102 text and image inputs, and MMEB-V2 scores computed with it differ by at most 0.1 points on six spot-checked tasks.}

\newcommand{\ParityMean}{0.99993}

\newcommand{\VtxtMin}{0.9996}
\newcommand{\VtxtMean}{0.99992}
\newcommand{\VtxtN}{240}
\newcommand{\VimgMin}{0.9973}
\newcommand{\VimgN}{64}
\newcommand{\VpkTxtCmax}{588}

\newcommand{\VdnTxtCmax}{1{,}147}

\newcommand{\VpkImgCmax}{33.4}
\newcommand{\VdnImgCmax}{107.3}
\newcommand{\VrelStall}{3.0}

\newcommand{\VegImgCmax}{106.9}
\newcommand{\Vrep}{median of three runs}
\newcommand{\VpkSpread}{3}
\newcommand{\Vversion}{0.31.1rc1}
\newcommand{\Vcond}{an otherwise idle GPU}

\newcommand{\ChainEG}{52.8}
\newcommand{\ChainEGrtn}{47.3}
\newcommand{\ChainEGgptq}{49.1}
\newcommand{\ChainMthree}{52.0}
\newcommand{\ChainMfour}{60.7}
\newcommand{\ChainMfive}{60.5}
\newcommand{\ChainSone}{60.1}
\newcommand{\ChainStwo}{59.7}

\newcommand{\ChainMini}{60.8}

\newcommand{\CtlRtnCI}{[$-$5.9, $-$5.1]}

\newcommand{\BitsText}{\Cref{tab:bits} rounds MINI's merged masters, which were trained for the mixed format, into four other formats. Storing every weight with 4 bits gains +0.5 points for 17\% more storage (228.9 vs.\ 196.2\,MB); the mixed format therefore gives up half a point for 33\,MB. Moving further down costs accuracy quickly: 3-bit feed-forward layers throughout lose 1.0 points for 8\,MB less, 3 bits everywhere 5.6, and 2-bit feed-forward layers in the first twelve text layers 10.8, although that format saves only 5\,MB. Without retraining, about 3.4-bit codes are the floor for this encoder; whether training on a 3-bit or 2-bit grid moves it is left open.}
\newcommand{\CtlText}{Training the same stage without fake quantization gives a better full-precision model (61.7, +1.6 points over stage~1), and the unquantized masters of stage~1 score the same (61.8), so training in the format does not cost full-precision quality. Compressing the full-precision model afterwards costs 2.3 points with round-to-nearest, 0.8 points below stage~1 (95\% CI [$-$1.0, $-$0.5]), and 1.9 points with GPTQ~\cite{gptq}, 0.3 points below stage~1 (95\% CI [$-$0.6, 0.0]), which is within noise. At this stage, after stage~0 has already placed the weights on the grid, training in the format and training first, then compressing with a calibrated method, therefore perform on par. The decisive difference lies earlier: compressing the bf16 source itself costs 5.5 points with round-to-nearest and still 3.7 with GPTQ (\cref{tab:chain}), whereas stage~0a recovers almost all of it by distilling on the grid. A second seed of stage~1 scores 60.3 (+0.1), which indicates the seed-to-seed variation of these controls; all other runs and controls use a single seed. With the source as the only teacher, relational distillation scores 60.4 and pointwise cosine regression 57.6 ($-$2.8, 95\% CI [$-$3.1, $-$2.5]), so the relational loss itself is worth 2.8 points and the pointwise control isolates it from the number of teachers. Replacing the single source teacher by all three teachers (stage~1) changes the score by $-$0.3 (95\% CI [$-$0.5, 0.0]), within noise; what the larger teachers add on MMEB-V2 is therefore small once the source itself has been distilled. All controls start from the end of stage~0, so they isolate the choices made in stage~1.}

\newcommand{\ChainMfourMTEBvsMINI}{$-$0.5}
\newcommand{\ChainMfourMTEBCI}{[$-$0.9, $-$0.0]}
\newcommand{\ChainMfourMTEBN}{129}

\newcommand{\ChainSoneVsSzb}{+0.3}
\newcommand{\ChainSoneVsSzbCI}{[$-$0.1, +0.8]}

\newcommand{\BudgetText}{Cutting the visual budget costs little at 140 tokens and much at 64: over all 36 image tasks MINI scores 58.7 at 140 tokens, 2.0 points lower than with 280 (95\% CI [$-$2.3, $-$1.8]), and 54.9 at 64, 5.9 points lower, while EmbeddingGemma~2 loses 1.4 points at 140 (\cref{tab:budget}); even at 64 tokens MINI remains 2.1 points above the source at 280. }

\newcommand{\SpotN}{8}
\newcommand{\SpotMaxAbs}{0.3}

\newcommand{\SzSingleALL}{60.4}
\newcommand{\SzSingleIND}{64.7}
\newcommand{\SzSingleOOD}{55.0}

\newcommand{\SzFpALL}{62.2}
\newcommand{\SzFpIND}{65.7}
\newcommand{\SzFpOOD}{57.9}

\newcommand{\SzMultiALL}{60.7}
\newcommand{\SzMultiIND}{64.8}
\newcommand{\SzMultiOOD}{55.6}

\newcommand{\SzSingleVsMulti}{$-$0.33}
\newcommand{\SzSingleVsMultiCI}{[$-$0.75, $+$0.12]}
\newcommand{\SzSingleWins}{16}
\newcommand{\SzSingleLosses}{19}
\newcommand{\SzFpVsMulti}{$+$1.51}
\newcommand{\SzFpGridLoss}{1.51}

\newcommand{\SzFpVsMultiCI}{[$+$0.88, $+$2.13]}
\newcommand{\SzFpWins}{29}
\newcommand{\SzFpLosses}{7}
\newcommand{\SzNoneALL}{53.9}
\newcommand{\SzNoneIND}{61.1}
\newcommand{\SzNoneOOD}{44.9}
\newcommand{\SzNoneVsMulti}{$-$6.80}
\newcommand{\SzNoneVsMultiAbs}{6.80}
\newcommand{\SzNoneVsMultiCI}{[$-$8.90, $-$4.88]}
\newcommand{\SzNoneLosses}{33}
\newcommand{\SzNoneVsSingleAbs}{6.47}
\newcommand{\SzNoneGap}{6.8}

\providecommand{\CtlText}{}\providecommand{\BitsText}{}

\title{\includegraphics[height=9mm]{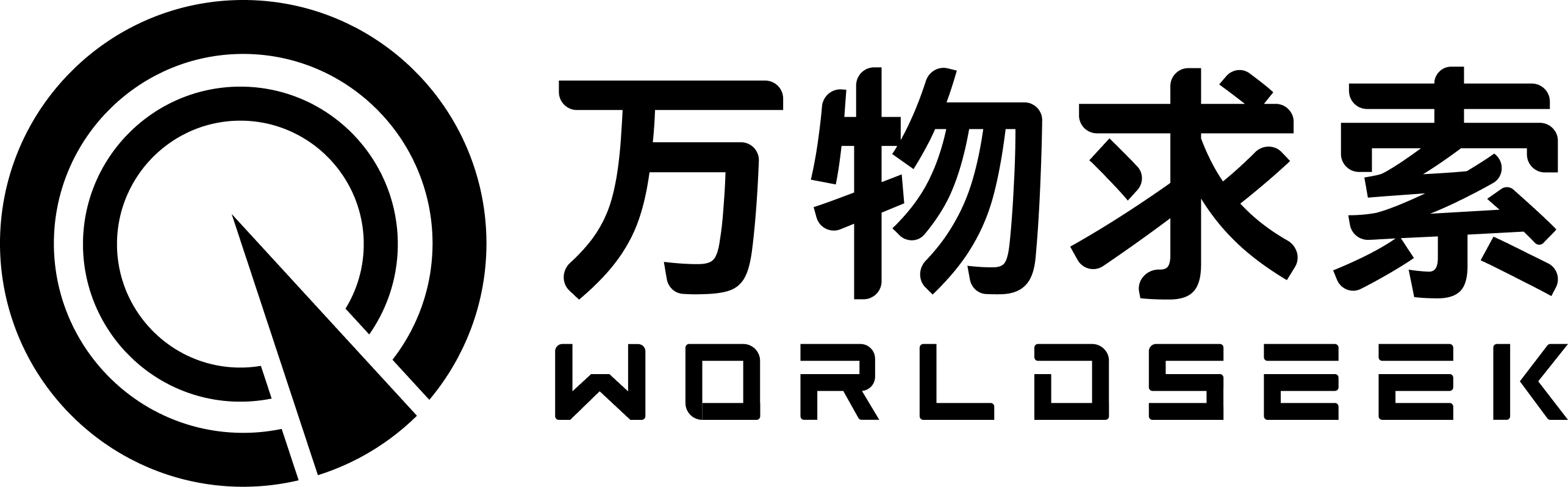}\\[5mm]
WorldSeek-Embedding-Mini:\\196\,MB Multimodal Embeddings via Grid-Native Distillation}

\author{Dailiang WEN$^{*}$\qquad Zhaocheng LIN$^{*}$\qquad Yijun LIANG\qquad Zhaokai LIANG$^{\dagger}$\\
WorldSeek-AI Team\\
{\small $^{*}$Equal contribution\qquad $^{\dagger}$Corresponding author}\\[6pt]
{\small\begin{tabular}{@{}r@{\quad}l@{}}
Hugging Face & \href{https://huggingface.co/WorldSeek-AI/WorldSeek-Embedding-Mini}{\texttt{https://huggingface.co/WorldSeek-AI/WorldSeek-Embedding-Mini}}\\
ModelScope & \href{https://modelscope.cn/models/WorldSeek-AI/WorldSeek-Embedding-Mini}{\texttt{https://modelscope.cn/models/WorldSeek-AI/WorldSeek-Embedding-Mini}}\\
GitHub & \href{https://github.com/WorldSeek-AI/WorldSeek-Embedding-Mini}{\texttt{https://github.com/WorldSeek-AI/WorldSeek-Embedding-Mini}}
\end{tabular}}}

\begin{document}
\twocolumn[{%
\renewcommand\twocolumn[1][]{#1}%
\maketitle
\vspace{-4mm}
\begin{center}
{\large\bfseries Abstract}\\[2mm]
\begin{minipage}{0.9\textwidth}
\small\setlength{\parindent}{0pt}\setlength{\parskip}{3pt}
We present \textbf{WorldSeek-Embedding-Mini} (MINI), a 0.44B-parameter text--image embedding model whose weights occupy \MiniSizeMB\,MB on disk.
MINI is trained with \emph{grid-native distillation}, which treats the low-bit deployment format as the training space rather than a post-hoc compression target: the student is optimized directly in its 3/4-bit storage format, learns the in-batch similarity rankings of much larger embedding teachers rather than their embeddings, and its training stages are combined by averaging their full-precision master weights without further training.
Keeping the EmbeddingGemma~2 architecture unchanged with 99.7\% of its parameters stored as 3- or 4-bit codes, MINI reaches, on the 36 image tasks of MMEB-V2, \MiniAll{} mean Hit@1, \DpubAll{} points above the published score of its bf16 source (\EGpubAll) at 22\% of its storage, and the highest score among the open models below 2\,GB that we compare. The gain comes from in-distribution tasks (\DpubIND), whose MMEB training splits we distill, while out-of-distribution tasks are on par (\DpubOOD); at the stage that brings most of the gain, training on the same data without the teachers scores \SzNoneGap{} points lower.
On MMTEB (131 multilingual text tasks), MINI scores \TMiniTask{} Mean(Task), \TDiffTaskAbs{} points below its source evaluated with the same official recipe, while matching it on retrieval; the gap is already present after the stage that distills on MMEB-train, and the later stages narrow it by only about half a point (\cref{sec:ablation}).
The model is served by vLLM directly from its packed weights, and the same codes run on CPUs through ONNX Runtime; on the NPU of two recent Snapdragon phones we validate short English text queries (about 0.1\,s each), while the NPU vision graph does not yet keep MINI's accuracy. Scores of our own runs are also reported on decontaminated test items, and the model is released under the Apache~2.0 license.
\end{minipage}
\end{center}
\vspace{5mm}
}]

\section{Introduction}
\label{sec:intro}
\begin{figure*}[t]
\centering
\includegraphics[width=\textwidth]{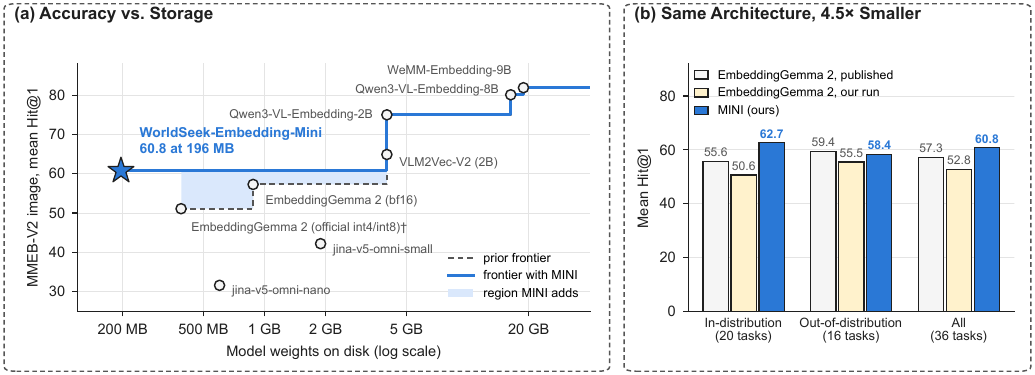}
\caption{\textbf{MINI moves the accuracy--storage frontier of open multimodal embedders.} (a) MMEB-V2 image score (36 tasks, mean Hit@1, all queries) against the size of the weights a deployment must store. MINI (\MiniSizeMB\,MB) lies above the prior frontier for every budget below about 4\,GB. Published scores except EmbeddingGemma~2 official int4/int8 and jina-v5-omni-small, measured by us; \textsuperscript{\textdagger}140 visual tokens, the maximum of that release. (b) MINI and its bf16 source EmbeddingGemma~2, which shares MINI's architecture at 4.5$\times$ its size. The gain is concentrated on in-distribution tasks; on the 16 out-of-distribution tasks MINI is on par with the published source ($-$1.0), and on the 11 of them whose benchmark training splits no stage uses the difference is $-$0.2 (\cref{sec:mmeb}).}
\label{fig:teaser}
\end{figure*}
Multimodal embedding models map text, images and documents into one vector space, so that a single nearest-neighbour index serves image search, visual question retrieval, document retrieval and multilingual text search~\cite{clip,siglip,vlm2vec,gme,qwen3vlemb}.
The strongest open models on MMEB-V2~\cite{vlm2vecv2} have 2--9B parameters; Qwen3-VL-Embedding-8B and WeMM-Embedding-9B ship 16.3 and 18.8\,GB of weights~\cite{qwen3vlemb,wemm}.
Many retrieval deployments are storage-constrained instead: the encoder has to sit next to the index and the application that queries it, on a single accelerator, a CPU server or an appliance.

EmbeddingGemma~2~\cite{embgemma2} shows that a 0.44B text--image encoder can be competitive at this scale, and Google provides an official int4/int8 release of it.
Two questions remain open.
First, how far below 4 bits can such an encoder be stored before the neighbour ordering that retrieval depends on degrades? Post-training quantization is accurate at 4--8 bits for generative models~\cite{llmint8,gptq,awq}, but much less is known below 4 bits for embedding geometry.
Second, can the lost quality be recovered, or exceeded, by distilling from much larger embedding teachers while training on the low-bit grid itself~\cite{llmqat,bitdistiller}?

Both questions share a premise that we revisit: that compression is a post-processing step applied to a model already trained in full precision. We start from the deployment format instead. If the format is fixed in advance, it can serve as the \emph{training space} itself, and the knowledge that matters for retrieval, which items are close to which, can be distilled from teachers far larger than any model that fits the budget. We call this \textbf{grid-native distillation} and summarize it in three principles (\cref{sec:paradigm}): (i) train in the deployment format, (ii) distill relations, not outputs, and (iii) merge in master space. \Cref{sec:analysis} tests each of them against a matched control.

MINI is our first instantiation, and for this encoder our experiments give a first answer to both questions: post-training quantization into a 3/4-bit format costs 5.5 points with round-to-nearest and 3.7 points with GPTQ (\cref{sec:ablation}); self-distillation on the grid recovers almost all of it, and distilling larger teachers on the grid goes beyond the source.
It keeps the EmbeddingGemma~2 architecture and inference code, stores every linear layer with 3 or 4 bits per weight (\cref{fig:quant}), and is trained on that grid with ranking distillation from WeMM-Embedding-9B and Qwen3-VL-Embedding-8B in four stages (\cref{fig:pipeline}). In the stage that brings most of the gain, training on the same data without these teachers scores \SzNoneGap{} points lower on MMEB-V2 (\cref{sec:stage0controls}).
As \cref{fig:teaser} shows, the resulting \MiniSizeMB\,MB model is above the source's published MMEB-V2 score by 3.5 points, a gain that comes from in-distribution tasks while out-of-distribution tasks stay on par; it is the strongest open model below 2\,GB in our comparison, and only the 2B--9B models remain above it.

Our main contributions are as follows:
\begin{itemize}[leftmargin=1.1em,itemsep=2pt,topsep=3pt,parsep=0pt]
\item \textbf{A training recipe for storage-bound encoders.} Grid-native distillation turns the deployment format from a compression target into the training space and distills the rankings of large embedding models; each of its principles is tested against a matched control, and a teacher-free control at stage-0b scale attributes \SzNoneGap{} of the 8.8 points gained in that stage to distilling the teachers (\cref{sec:paradigm,sec:analysis}).
\item \textbf{A storage-efficient multimodal embedder.} MINI stores 0.44B parameters in a \MiniSizeMB\,MB weight file (3.4-bit codes on average; 3.58 bits per parameter including scales, zero points and bf16 tensors) and reaches \MiniAll{} on MMEB-V2 image tasks, the highest among the open models below 2\,GB that we compare (\cref{sec:results}).
\item \textbf{An instantiation on a 3/4-bit grid.} Quantization-aware multi-teacher ranking distillation, corpus-scale online distillation, and a training-free merge of the two stages; the merge recovers the in-distribution score lost in stage~2 while keeping its out-of-distribution gains (\cref{sec:ablation}).
\item \textbf{Serving from the packed weights.} vLLM serves MINI directly from its packed weights for text, image and image+text requests, and the served embeddings match the sentence-transformers reference to a minimum cosine of \VtxtMin{} on texts and \VimgMin{} on images (\cref{sec:deploy}). The same codes run in ONNX Runtime on CPUs and, for short text queries, on the NPU of two Snapdragon phones within 0.2 points of the GPU on MSCOCO text-to-image retrieval (\cref{sec:cpu,sec:phone}).
\item \textbf{A decontaminated evaluation.} Every test item of both benchmarks is checked against every recorded training source; scores of our runs are reported on all items and on the decontaminated items (\cref{sec:protocol}).
\end{itemize}

\section{Related Work}
\label{sec:related}
\textbf{Text and multimodal embeddings.} Contrastive dual encoders~\cite{sbert,dpr,contriever} became general-purpose through large weakly supervised corpora~\cite{e5,bge,gecko} and LLM backbones~\cite{e5mistral,nvembed,qwen3emb}; MMTEB~\cite{mmteb} measures their multilingual coverage. CLIP-style dual towers~\cite{clip,align,siglip} align images and captions, and universal retrievers~\cite{uniir,mmembed} and MLLM-based embedders~\cite{e5v,vlm2vec,gme,colpali} extend this to instructions, interleaved inputs and documents. Qwen3-VL-Embedding~\cite{qwen3vlemb}, WeMM-Embedding~\cite{wemm} and jina-v5-omni~\cite{jinaomni} represent the current state of the art, and EmbeddingGemma~2~\cite{embgemma2} targets the sub-billion range.

\textbf{Compression.} Knowledge distillation~\cite{hinton,minilm,tinybert} and its relational and ranking variants~\cite{rkd,marginmse,rocketqa} transfer similarity structure rather than individual outputs. Post-training quantization~\cite{llmint8,gptq,awq,smoothquant,quarot} is accurate at 4--8 bits; quantization-aware training~\cite{ste,lsq,llmqat,bitdistiller} and mixed precision~\cite{haq,hawq} reach lower bit widths. Matryoshka representations~\cite{mrl} shorten the vectors rather than the weights. Averaging the weights of models that share an initialization can combine their strengths without further training~\cite{modelsoups,wiseft}. These lines are usually applied in sequence: a model is distilled in full precision and quantized afterwards. Grid-native distillation applies them jointly, distilling relational structure into the quantized model itself and merging its quantization-aware descendants in master space.

\section{Model Architecture}
\label{sec:model}
MINI uses the EmbeddingGemma~2 text--image architecture~\cite{embgemma2} without modification (\cref{tab:arch}); the audio branch is removed and the video path is unused.

In the vision tower, $16{\times}16$ patches pass 16 full-attention layers; $3{\times}3$ pooling and a $768{\to}512$ projection turn them into vectors that fill the image slots of the text sequence. Each of the 24 text layers applies attention, a gated feed-forward network and a per-layer-embedding (PLE) gate fed by one shared projection of the input embeddings; the embedding is the L2-normalized mean of the $512{\to}768$ projected tokens. \Cref{sec:archdetails} gives the equations.

\begin{table}[t]
\centering\small
\caption{\textbf{Encoder dimensions} (from the model configuration). Parameters count the text and vision towers loaded for inference.}
\label{tab:arch}
\setlength{\tabcolsep}{5pt}
\begin{tabular*}{\columnwidth}{@{\extracolsep{\fill}}lrr@{}}
\toprule
 & Vision & Text \\
\midrule
Layers & 16 & 24 \\
Hidden / FFN width & 768 / 3,072 & 512 / 2,048 \\
Query heads & 12 & 4 \\
Head size, KV heads (local) & 64, 12 & 256, 2 \\
Head size, KV heads (global) & -- & 512, 1 \\
Attention span & whole image & 512 tokens$^{*}$ \\
Vocabulary & -- & 262,144 \\
Output projection & 768 $\to$ 512 & 512 $\to$ 768 \\
Parameters & \multicolumn{2}{r}{438.76M (text tower 0.27B)} \\
\bottomrule
\multicolumn{3}{@{}l}{\footnotesize $^{*}$In 20 of the 24 layers; the other 4 attend to all tokens.}
\end{tabular*}
\end{table}

\begin{figure*}[t]
\centering
\includegraphics[width=\textwidth]{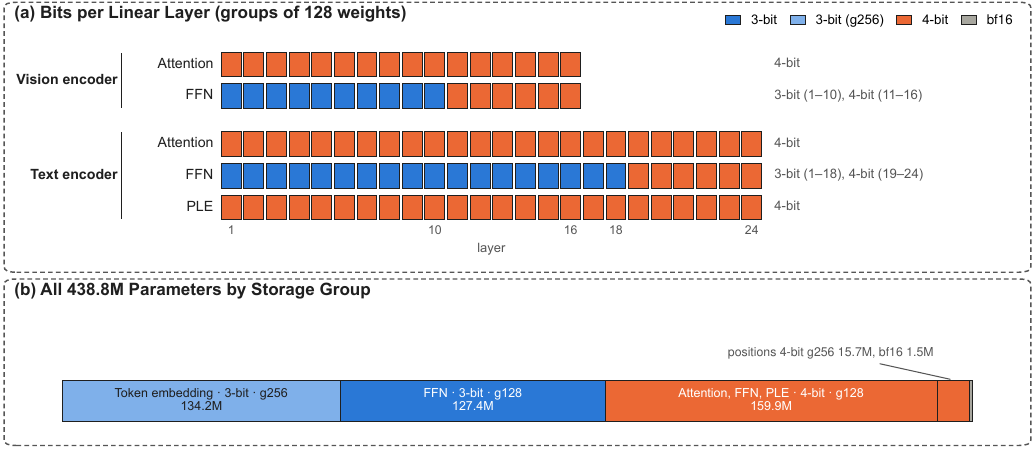}
\caption{\textbf{Where the bits go.} (a) Precision of every linear layer of the vision and text encoders (groups of 128 weights). Feed-forward layers, the largest blocks, use 3 bits in the early layers; attention and the per-layer-embedding (PLE) branches use 4 bits throughout. (b) All 438.8M parameters by storage group: 261.6M are stored with 3 bits, 175.6M with 4 bits and 1.5M in bf16: 3.4-bit codes on average, and 3.58 bits per parameter once scales, zero points and bf16 tensors are counted.}
\label{fig:quant}
\end{figure*}

\textbf{Mixed 3/4-bit storage.} \Cref{fig:quant} shows the precision of every weight group. All linear layers are quantized in groups of 128 weights: attention and PLE layers with 4 bits, feed-forward layers with 3 bits in the first 18 text layers and the first 10 vision layers and with 4 bits in the later layers. The token-embedding table uses 3 bits and the vision position tables 4 bits, both in groups of 256, with the 24 special-token rows kept dense. Each group stores an fp16 scale $s_g$ and a 4-bit zero point $z_g$,
\begin{equation}
\hat w = s_g\,(q-z_g),\quad q\in\{0,\dots,2^{b}-1\},\quad b\in\{3,4\}.
\end{equation}
Three small projections and all normalization scales (0.34\% of parameters) stay in bf16. The exported weight file is \MiniSizeBytes{} bytes (\MiniSizeMB\,MB); the complete package with tokenizer and configuration is \MiniPkgMB\,MB. At inference, kernels expand weight tiles to bf16 on the fly and accumulate in fp32, so the bit widths reduce storage and memory traffic, not arithmetic precision.

\section{Training Data}
\label{sec:data}
\Cref{tab:data} summarizes the data seen by the weights of MINI. Stage~0 (\cref{sec:stage0}) distills on English text-retrieval pairs, English--Chinese translation pairs and the public MMEB-V2 training split (MMEB-train) of all 20 in-distribution image tasks; stage~1 uses six sources with a balanced draw; stage~2 streams rows round-robin from \mbox{WorldSeek-Embed-Mix}, our training mixture built from 98 public datasets grouped into twelve task families, with at most about 43k rows per source (one sweep without replacement over a 429M-row candidate pool). Instruction, preference and question-answering corpora are converted into query--target pairs (the instruction or question with its image as the query, the reference answer or source passage as the target). Multi-image inputs are tiled into one deterministic mosaic, and videos enter only as three sampled frames; MINI is therefore not trained or evaluated for temporal video understanding. Following VLM2Vec~\cite{vlm2vec}, stages~0 and~2 use MMEB-train (114,052 and 309,121 rows), which exists only for in-distribution tasks. Stages~0 and~1 use no training data of an out-of-distribution task, but stage~0 uses the image-classification split of MMEB-train whose classes ImageNet-A and ImageNet-R share, and Visual Genome images from the Visual7W training split, the image source of GQA; COCO images enter through several in-distribution training splits. Stage~2 is different: two of its aggregated sources contain the training splits of out-of-distribution tasks, one those of OVEN, EDIS and FashionIQ and the other those of ScienceQA and TextVQA, and we did not break these sources down by sub-dataset. For MINI these five tasks are therefore not strictly out-of-distribution, although every duplicated test item was removed. The test-image audit of \cref{sec:protocol} removes every duplicate test image, but not this closeness of image distributions.

\textbf{Test-set filtering at the source.} Before training, the stage-2 data producer indexed all \EvalImgIndex{} test images of MMEB-V2 by pixel SHA-256 and 64-bit dHash, and all benchmark texts by MinHash. A candidate row is dropped if any of its images is within Hamming distance 6 of a test image or if its text has Jaccard similarity $\ge$0.8 with a test text. This removed 120,978 rows matching MMEB-V2 and 183,718 rows matching other public test sets, in addition to 41,797 rows from non-training splits or internal development sets and 5,274 rows with quality problems, missing fields or unreadable media.

\begin{table}[t]
\centering\footnotesize
\caption{\textbf{Training data of MINI.} Rows: distinct query--target pairs drawn into the checkpoints that lead to MINI. Stage~0: sub-stage (b) for the first three rows and sub-stage (c) for the fourth; sub-stage (a) draws 55,179 further rows from the same text sources and three of the same MMEB-train splits, overlapping with (b). Stage~1: 2,048 updates; stage~2: 25,000 updates.}
\label{tab:data}
\setlength{\tabcolsep}{3pt}
\begin{tabularx}{\columnwidth}{@{}>{\raggedright\arraybackslash}Xrrr@{}}
\toprule
Task family & Sources & Rows & Share \\
\midrule
\multicolumn{4}{@{}l}{\emph{Stage 0} (three sub-stages, cached teachers)} \\
Text--text retrieval & 1 & 39,906 & 20.3\% \\
Translation pairs (en--zh) & 1 & 19,637 & 10.0\% \\
MMEB-train, 20 in-distribution tasks & 20 & 114,052 & 57.9\% \\
Stage-1 sources (sub-stage (c)) & 6 & 23,453 & 11.9\% \\
\quad Total, sub-stages (b) and (c) & 28 & 197,048 & \\
\midrule
\multicolumn{4}{@{}l}{\emph{Stage 1} (offline teacher cache)} \\
Text--text retrieval & 4 & 40,710 & 69.8\% \\
Image--text captions & 1 & 7,515 & 12.9\% \\
Document-image retrieval & 1 & 10,127 & 17.4\% \\
\quad Total (distinct pairs) & 6 & 58,352 & \\
\midrule
\multicolumn{4}{@{}l}{\emph{Stage-1 continuation} (initializes stage 2)} \\
Stage-1 sources & 6 & 49,771 & 86.8\% \\
Document-image retrieval & 1 & 7,592 & 13.2\% \\
\quad Total (distinct pairs) & 7 & 57,363 & \\
\midrule
\multicolumn{4}{@{}l}{\emph{Stage 2} (WorldSeek-Embed-Mix, online teachers)} \\
Text--text retrieval & 13 & 520,970 & 16.3\% \\
Text NLI / STS & 1 & 42,624 & 1.3\% \\
Text instruction data & 6 & 179,566 & 5.6\% \\
Image--text retrieval \& classification & 12 & 389,857 & 12.2\% \\
Image question answering & 11 & 333,240 & 10.4\% \\
Image captions & 4 & 168,320 & 5.3\% \\
Image instruction data & 9 & 379,008 & 11.9\% \\
Image preference data & 6 & 176,996 & 5.5\% \\
Document-image retrieval & 9 & 382,976 & 12.0\% \\
Document-image QA & 5 & 176,724 & 5.5\% \\
Document OCR / transcription & 3 & 84,550 & 2.6\% \\
Multi-image and sampled video frames & 19 & 361,278 & 11.3\% \\
\quad Total (rows) & 98 & 3,196,109 & \\
\bottomrule
\end{tabularx}
\end{table}

\section{Training Pipeline}
\label{sec:training}
\subsection{Grid-native distillation}
\label{sec:paradigm}
Let $\mathcal Q_b$ be the storage format fixed by the deployment budget (here 3/4-bit groups, \cref{fig:quant}), $\theta$ full-precision master weights and $f_{\mathcal Q_b(\theta)}$ the deployed encoder. Conventional pipelines optimize $\theta$ for $f_\theta$ and apply $\mathcal Q_b$ afterwards, so every training signal is computed on a model that is never deployed. Grid-native distillation instead optimizes the deployed model directly and follows three principles.

\textbf{(i) Train in the deployment format.} Every forward pass uses $\mathcal Q_b(\theta)$, with gradients passed to $\theta$ by a straight-through estimator; the evaluated model is exactly the stored one, so no post-hoc calibration remains.

\textbf{(ii) Distill relations, not outputs.} A low-bit student cannot reproduce the coordinates of a teacher with a different width and space, but it can reproduce which candidates the teacher ranks above which. Matching in-batch similarity distributions transfers this geometry from teachers of a different size, architecture or embedding dimension, and lets several teachers be combined.

\textbf{(iii) Merge in master space.} Training stages that start from a common ancestor can be combined by averaging their masters $\theta$ and re-applying $\mathcal Q_b$, at no training cost. Merging before quantization keeps the result on the grid; in MINI, the merge recovers what the later stage loses through drift (\cref{sec:ablation}).

The principles combine known ingredients, quanti\-zation-aware training~\cite{llmqat,bitdistiller}, relational distillation~\cite{rkd,marginmse} and weight averaging~\cite{modelsoups,wiseft}; what we add is their joint use for a low-bit multimodal encoder and the controls of \cref{sec:analysis}, which measure what each contributes. The rest of this section describes how MINI implements them.

\subsection{Overview}
\begin{figure*}[t]
\centering
\resizebox{\textwidth}{!}{
\begin{tikzpicture}[x=1cm,y=1cm,font=\sffamily\scriptsize]
\definecolor{dF}{HTML}{D5E8D4}\definecolor{dE}{HTML}{82B366}
\definecolor{mF}{HTML}{DAE8FC}\definecolor{mE}{HTML}{6C8EBF}
\definecolor{kF}{HTML}{F5F5F5}\definecolor{kE}{HTML}{666666}
\definecolor{tF}{HTML}{E1D5E7}\definecolor{tE}{HTML}{9673A6}
\definecolor{sF}{HTML}{FFF2CC}\definecolor{sE}{HTML}{D6B656}
\definecolor{b3}{HTML}{2A78D6}\definecolor{ink}{HTML}{1F1F1F}\definecolor{ink2}{HTML}{555555}
\tikzset{
  base/.style={rounded corners=1.5pt, align=center, font=\sffamily\scriptsize, inner sep=2pt, line width=0.6pt, text width=2.55cm, minimum height=0.82cm},
  data/.style={base, draw=dE!85!black, fill=dF},
  meth/.style={base, draw=mE!85!black, fill=mF},
  mod/.style={base, draw=kE, fill=kF, minimum height=0.66cm},
  score/.style={rounded corners=1pt, draw=sE, fill=sF, line width=0.5pt, font=\sffamily\tiny\bfseries, inner xsep=2pt, inner ysep=1pt},
  arr/.style={-{Stealth[length=1.8mm,width=1.3mm]}, line width=0.55pt, draw=ink},
  panel/.style={draw=ink2, rounded corners=5pt, line width=0.7pt, dash pattern=on 3pt off 2pt, inner xsep=5pt, inner ysep=6pt},
  ptitle/.style={font=\sffamily\bfseries\small, text=ink, anchor=south west, inner sep=1pt},
  lg/.style={rounded corners=1pt, minimum width=3.2mm, minimum height=2.2mm, inner sep=0, line width=0.6pt}
}
\node[mod]  (src) at (1.45,2.6) {\textbf{EmbeddingGemma\,2}\\[-1pt]{\tiny bf16, 0.44B}};
\node[meth] (s0a) at (1.45,1.55) {(a) self-distillation\\onto the 3/4-bit grid};
\node[meth] (s0b) at (1.45,0.45) {(b) 2 cached teachers,\\MMEB-train (20 tasks)};
\node[meth] (s0c) at (1.45,-0.65) {(c) 3 cached teachers,\\warm-up, 512 steps};
\draw[arr] (src)--(s0a); \draw[arr] (s0a)--(s0b); \draw[arr] (s0b)--(s0c);
\node[score, anchor=west] (scA) at ([xshift=2pt]src.east)  {\ChainEG};
\node[score, anchor=west] (scB) at ([xshift=2pt]s0a.east)  {\ChainMthree};
\node[score, anchor=west] (scC) at ([xshift=2pt]s0b.east)  {\ChainMfour};
\node[score, anchor=west] (scD) at ([xshift=2pt]s0c.east)  {\ChainMfive};
\node[data] (d1) at (5.35,-0.65) {6 sources, 58k pairs\\text, image, document};
\node[meth] (m1) at (5.35,0.95) {Ranking distillation\\with QAT, 3 teachers\\2{,}048 steps};
\node[mod]  (c1) at (5.35,2.6) {\textbf{Stage-1 checkpoint}\\[1pt]\fcolorbox{sE}{sF}{\tiny\bfseries\ChainSone}};
\draw[arr] ([yshift=-2.2mm]s0c.east) -- ++(0.95,0) |- ([yshift=-1mm]m1.west);
\draw[arr] (d1)--(m1); \draw[arr] (m1)--(c1);
\node[mod]  (init) at (8.9,2.6) {Init: stage 1\\+1{,}280 QAT steps};
\draw[arr, dash pattern=on 2pt off 1.5pt] (c1.east) -- (init.west);
\node[data] (d2) at (8.9,-0.65) {98 sources, 3.2M rows\\test-image index filter};
\node[meth] (m2) at (12.1,-0.65) {Online 2-teacher\\distillation, 25{,}000 steps};
\node[mod]  (c2) at (12.1,2.6) {\textbf{Stage-2 checkpoint}\\[1pt]\fcolorbox{sE}{sF}{\tiny\bfseries\ChainStwo}};
\draw[arr] (d2)--(m2);
\draw[arr] (init.south) -- ++(0,-1.0) -| ([xshift=-6mm]m2.north);
\draw[arr] ([xshift=6mm]m2.north) -- ([xshift=6mm]c2.south);
\node[meth] (merge) at (15.75,2.6) {Uniform weight merge\\$\tfrac12\,\theta_{\text{stage 1}}+\tfrac12\,\theta_{\text{stage 2}}$};
\node[meth] (quant) at (15.75,0.95) {Quantize to 3/4-bit\\groups of 128 / 256};
\node[base, draw=b3, line width=1.1pt, fill=mF, minimum height=0.66cm] (mini) at (15.75,-0.65) {\textbf{MINI}, 196.2\,MB\\[1pt]\fcolorbox{sE}{sF}{\tiny\bfseries\ChainMini}};
\draw[arr] (c2)--(merge); \draw[arr] (merge)--(quant); \draw[arr] (quant)--(mini);
\draw[arr] (c1.north) -- ++(0,0.95) -| ([xshift=9mm]merge.north);
\begin{scope}[on background layer]
\node[panel, fit=(src)(s0a)(s0b)(s0c)(scA)(scB)(scC)(scD)] (p0) {};
\node[panel, fit=(d1)(m1)(c1)] (p1) {};
\node[panel, fit=(init)(d2)(m2)(c2)] (p2) {};
\node[panel, fit=(merge)(quant)(mini)] (p3) {};
\end{scope}
\node[ptitle] at ([yshift=1.5pt]p0.north west) {Stage 0};
\node[ptitle] at ([yshift=1.5pt]p1.north west) {Stage 1};
\node[ptitle] at ([yshift=1.5pt]p2.north west) {Stage 2};
\node[ptitle] at ([yshift=1.5pt]p3.north west) {Stage 3};
\node[base, draw=tE!85!black, fill=tF, text width=16.2cm, minimum height=0.44cm] (teach) at (9.0,-2.15)
  {\textbf{Teachers}: WeMM-Embedding-9B, Qwen3-VL-Embedding-8B (stages 0--2); EmbeddingGemma\,2 (stages 0--1)};
\draw[arr] (teach.north -| m1) -- (d1.south -| m1) ++(0,0);
\draw[arr] (teach.north -| m2) -- (m2.south);
\draw[arr] (teach.north -| s0b) -- (s0c.south);
\node[anchor=east, inner sep=1pt] (T4) at ([yshift=-4.5mm]p3.east |- teach.south) {MMEB-V2 (decont.)};
\node[score, anchor=east] (L4) at ([xshift=-1.5pt]T4.west) {00.0};
\node[anchor=east, inner sep=1pt] (T3) at ([xshift=-6pt]L4.west) {Model};
\node[lg, draw=kE, fill=kF, anchor=east] (L3) at ([xshift=-1.5pt]T3.west) {};
\node[anchor=east, inner sep=1pt] (T2) at ([xshift=-6pt]L3.west) {Method};
\node[lg, draw=mE!85!black, fill=mF, anchor=east] (L2) at ([xshift=-1.5pt]T2.west) {};
\node[anchor=east, inner sep=1pt] (T1) at ([xshift=-6pt]L2.west) {Data};
\node[lg, draw=dE!85!black, fill=dF, anchor=east] (L1) at ([xshift=-1.5pt]T1.west) {};
\end{tikzpicture}
}
\caption{\textbf{Training pipeline of MINI.} \emph{Stage 0} moves the source onto the 3/4-bit grid by self-distillation and then distills two cached teachers on the MMEB training split. \emph{Stage 1} distills the rankings of three teachers, embedded once in advance. \emph{Stage 2} continues a descendant of the stage-1 checkpoint at corpus scale with two teachers running online. \emph{Stage 3} averages the stage-1 and stage-2 master weights without further training and quantizes the result. Yellow boxes: MMEB-V2 score of each checkpoint (decontaminated queries, \cref{tab:chain}).}
\label{fig:pipeline}
\end{figure*}
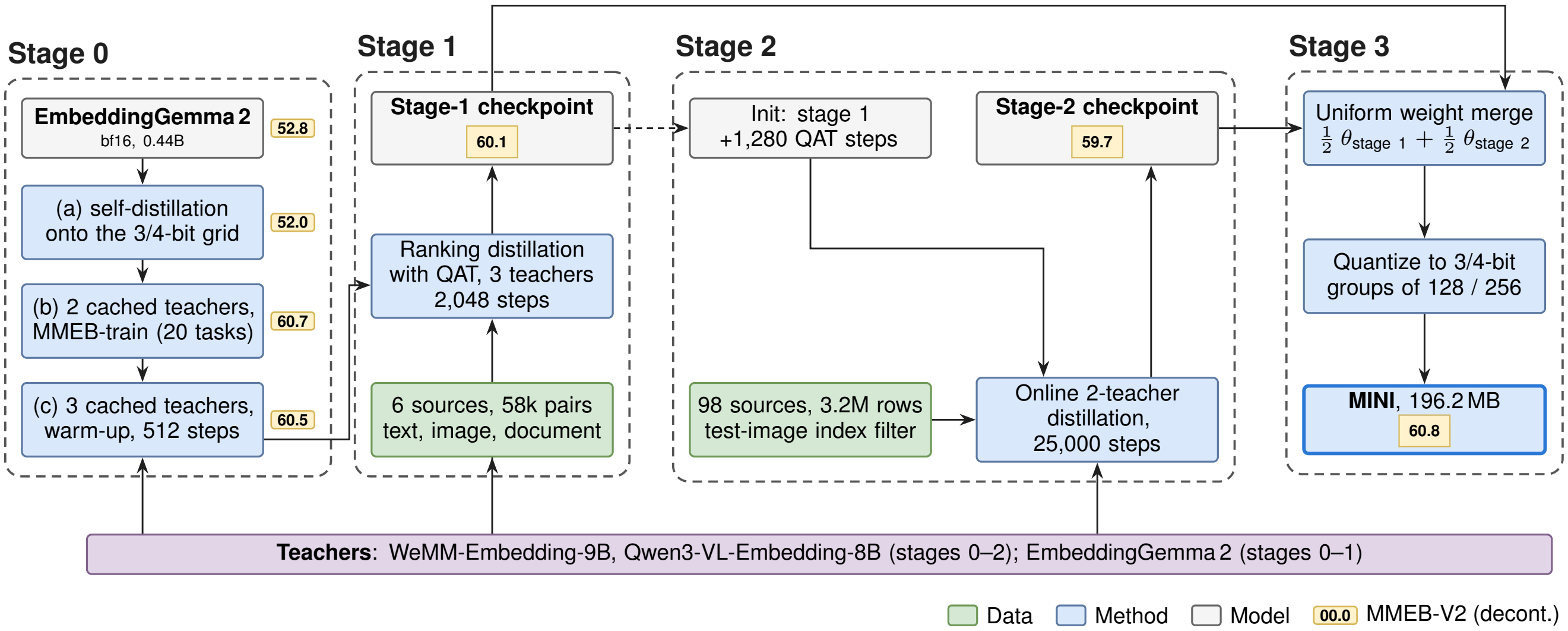

\Cref{fig:pipeline} gives an overview and \cref{tab:hparams} the settings. All stages train fp32 master weights and round them to the 3/4-bit grid in every forward pass with a straight-through estimator~\cite{ste}; only the rounded weights are ever evaluated.

\subsection{Stage 0: early quantization-aware distillation}
\label{sec:stage0}
Stage~0 moves the source model onto the low-bit grid in three sub-stages, each initialized from the previous one. (a)~Self-distillation: 2,400 updates of 32 queries (one positive and three negatives each) against the frozen full-precision source, with a contrastive loss, a ranking KL, a pointwise cosine term and a feature-matching loss on four text and four vision layers; the grid is ramped in over the first 800 updates. Data: the two text sources of \cref{tab:data} and three MMEB-train splits (one classification and two question-answering splits). (b)~Two-teacher distillation: a run of 12,000 updates of 160 queries, of which the checkpoint after update 4,000 is used, with WeMM-Embedding-9B (weight 0.7) and Qwen3-VL-Embedding-8B (0.3), whose embeddings of all 395,346 entities (queries and candidates) of the admitted training pool were cached once; the loss is InfoNCE plus a bidirectional ranking KL to both teachers. Data: the MMEB-train splits of all 20 in-distribution tasks (about 4,000 queries per task, plus the larger subsets of (a) for its three splits) together with the text sources of (a); update 4,000 was selected on the internal development set, and all stage-0b results refer to this checkpoint. (c)~Three-teacher warm-up: 512 updates of 64 pairs on the six stage-1 sources with the three cached teachers of stage~1 and uniform teacher weights. All sub-stages train fp32 masters on a 3/4-bit grid in groups of 128 (attention 4-bit, token embeddings 3-bit; feed-forward layers 3-bit in sub-stage (a) and 3-bit except the last 8 text and 6 vision layers in (b) and (c)) with at most 120 visual tokens. \Cref{tab:chain} reports every sub-stage on MMEB-V2.

\subsection{Stage 1: quantization-aware ranking distillation}
\label{sec:stage1}
Stage~1 starts from the end of stage~0 and runs 2,048 updates of 64 query--target pairs. WeMM-Embedding-9B, Qwen3-VL-Embedding-8B and the bf16 EmbeddingGemma~2 embed 32,766 training pairs once, in advance. Each batch takes 32 pairs from this cached subset and 32 uniformly from the full pool of the step's source, so the 131,072 draws cover 58,352 distinct pairs: 29,414 of the 32,766 cached pairs (the other 3,352 are never drawn) and 28,938 uncached ones. Cached pairs receive the contrastive and distillation losses, uncached pairs the contrastive loss only; 91,758 of the 131,072 draws carry teacher targets.
With student similarities $S=QD^\top/0.07$, positive sets $\mathcal P_i$ and excluded sets $\mathcal E_i$,
\begin{align}
\mathrm{NCE}(S)&=-\frac{1}{B}\sum_{i=1}^{B}\log\frac{\sum_{j\in\mathcal P_i}e^{S_{ij}}}{\sum_{j\notin\mathcal E_i}e^{S_{ij}}},\\
\Lcon&=\tfrac12\big[\mathrm{NCE}(S)+\mathrm{NCE}(S^\top)\big].
\end{align}
For the rows $c$ with cached teacher embeddings, let $T_m=\hat Q_m\hat D_m^\top/0.05$ denote the teacher similarities and $D(T,S)$ the divergence $\mathrm{KL}\big(\sigma(T)\,\Vert\,\sigma(S)\big)$ between row-wise softmax distributions $\sigma$; then
\begin{equation}
\Lrel=\sum_m\frac{w_m}{2}\big[D(T_m,S_c)+D(T_m^\top,S_c^\top)\big],
\end{equation}
and $\mathcal L=\tfrac12\Lcon+\tfrac12\Lrel$. The teacher weights $w_m=0.1+0.7\,\mathrm{softmax}(a_m/0.05)$ follow each teacher's in-batch top-1 accuracy $a_m$ and end at 0.40, 0.26 and 0.34 for WeMM-Embedding-9B, Qwen3-VL-Embedding-8B and EmbeddingGemma~2. A pair is removed from the denominator when all three teachers rate it at least as similar as the positive (3,425 pairs). Half of each batch is drawn as two clusters of teacher-similar pairs. Activations are recomputed per micro-batch~\cite{gradcache}.

\subsection{Stage 2: online distillation at corpus scale}
\label{sec:stage2}
Stage~2 is initialized from a continuation of the stage-1 checkpoint, trained for 1,280 further updates with an added document-retrieval source; these updates are not counted in the 25,000 updates of stage~2. Each update streams 128 rows from the 98 sources, embeds them with the student and with WeMM-Embedding-9B and Qwen3-VL-Embedding-8B running online in bf16, and minimizes InfoNCE plus relation KL to both teachers (weight 0.5 each), applied to rows that the teacher itself ranks correctly. A pointwise anchor to the frozen initialization,
\begin{equation}
\Lanc = 5.0\,\big(1-\cos(e,e_0)\big) + 0.5\,\mathrm{KL}_{\mathrm{rel}}\big(e_0\,\Vert\,e\big),
\end{equation}
is applied to every encoded item, and NLI pairs with graded labels use a cosine regression term. The checkpoint after 25,000 updates (3.2M rows) enters the merge.

\subsection{Stage 3: training-free weight-space merge}
\label{sec:stage3}
MINI is the uniform average of the stage-1 and stage-2 fp32 masters,
\begin{equation}
\theta_{\mathrm{MINI}}=\mathcal Q\big(\tfrac12\theta_{\text{stage 1}}+\tfrac12\theta_{\text{stage 2}}\big),
\end{equation}
where $\mathcal Q$ rounds to the format of \cref{fig:quant}. The merge rule and the two candidates, merging with stage~1 or with the stage-2 initialization (\cref{tab:chain}), were fixed before any candidate was scored on a benchmark.

\begin{table*}[t]
\centering\footnotesize
\caption{\textbf{Training settings.} EG2 prefixes: \texttt{task: search result | query:} for queries and \texttt{title: none | text:} for documents, the prefixes also used at evaluation. Training used at most 120--140 visual tokens per image (280 for documents); evaluation uses 280. $^{\ddagger}$Checkpoint selected at update 4,000 of a 12,000-update run. $^{\S}$The stage-1 checkpoint trained for 1,280 further updates on the stage-1 sources plus a document-retrieval source (\cref{tab:data}); these updates precede the 25,000 updates of stage~2.}
\label{tab:hparams}
\setlength{\tabcolsep}{5pt}
\renewcommand{\arraystretch}{1.3}
\begin{tabular*}{\textwidth}{@{\extracolsep{\fill}}llll@{}}
\toprule
 & \textbf{Stage 0} (a / b / c) & \textbf{Stage 1} & \textbf{Stage 2} \\
\midrule
Initialization & EG2 / (a) / (b) & stage 0 & stage-1 continuation$^{\S}$ \\
Updates $\times$ batch & 2,400$\times$32 / 4,000$^{\ddagger}\times$160 / 512$\times$64 & 2,048 $\times$ 64 & 25,000 $\times$ 128 \\
Teachers & EG2 / WeMM, Qwen3-VL / all three & WeMM-9B, Qwen3-VL-8B, EG2 & WeMM-9B, Qwen3-VL-8B \\
Teacher embeddings & cached offline & cached offline & bf16, online \\
\addlinespace[3pt]
Loss & NCE+KL+cos+feature / NCE+KL / NCE+KL & InfoNCE + ranking KL & InfoNCE + relation KL + anchor \\
Optimizer & AdamW, lr $2{\cdot}10^{-5}$ / $2{\cdot}10^{-5}$ / $10^{-5}$ & AdamW, lr $10^{-5}$, wd 0.01 & AdamW, lr $10^{-5}$, 50 warm-up \\
Temperature (student / teacher) & 0.07 / 0.07 (c: 0.05) & 0.07 / 0.05 & 0.05 / 0.05 \\
\addlinespace[3pt]
Visual tokens & $\le$120 & $\le$120 & 140 (280 for documents) \\
Text prompts & EG2 prefixes / EG2 prefixes / none & none & EG2 prefixes \\
\bottomrule
\end{tabular*}
\end{table*}

\section{Evaluation Protocol}
\label{sec:protocol}
\textbf{Scope and comparison set.} We evaluate on the two benchmarks used by the Qwen3-VL-Embedding report~\cite{qwen3vlemb}: the image part of MMEB-V2~\cite{vlm2vecv2} and MMTEB~\cite{mmteb}. The models and their roles are fixed in advance: the \emph{source} (EmbeddingGemma~2, bf16), \emph{same-tier} models (its official int4/int8 release, jina-v5-omni nano and small), \emph{reference} models (VLM2Vec-V2, Qwen3-VL-Embedding-2B; on text also BGE-M3, mE5-large-instruct, Qwen3-Embedding-0.6B) and the two \emph{teachers}. Parameters count only the towers loaded for the benchmark.

\textbf{MMEB-V2.} 36 image tasks in four categories (classification 10, question answering 10, retrieval 12, grounding 4), 1,000 queries each, scored by Hit@1 against task-supplied candidates. Following VLM2Vec~\cite{vlm2vec,vlm2vecv2}, 20 tasks are in-distribution (IND) and 16 are out-of-distribution (OOD) with respect to the MMEB training split. We use the official Qwen3-VL-Embedding evaluation code and data unchanged; it reproduces the published scores of Qwen3-VL-Embedding-2B and of our teacher Qwen3-VL-Embedding-8B to within 0.1 points (74.9 vs.\ 75.0 and 80.1 vs.\ 80.1). EmbeddingGemma~2 and MINI are encoded through the official sentence-transformers interface with the task prefixes of the EmbeddingGemma~2 report: \texttt{task: classification | query:} for classification, \texttt{task: question answering | query:} for question answering and \texttt{task: search result | query:} otherwise; targets use the symmetric classification prefix or \texttt{title: none | text:}. Images are passed without a prefix and resized to at most 280 visual tokens. Before MINI was run, we fixed the remaining input layout on the bf16 source: of four variants (MMEB task instruction kept or dropped, image before or after the text) tested on ten tasks, dropping the instruction and placing the text first came closest to the published scores and is used for every run.

\textbf{MMTEB.} All 131 tasks of MTEB(Multilingual, v2) with each task's main metric; we report Mean(Task), Mean(Type) over nine task types and the mean over the 18 retrieval tasks. Both EmbeddingGemma~2 and MINI use the recipe of the public leaderboard entry of EmbeddingGemma~2 in \texttt{mteb}: one task-specific instruction per task (\texttt{task: \{instruction\} | query:}), \texttt{title: \ldots{} | text:} documents for retrieval tasks, and a maximum length of 8,192 tokens.

\textbf{Same-tier models we measured.} The only official low-bit EmbeddingGemma~2 for text and images is Google's LiteRT-LM release (text int4, vision int8, \EGqSizeMB\,MB). We run it through the LiteRT-LM runtime at 140 visual tokens, the maximum it supports, and also run the bf16 source at 140 tokens to separate the budget from quantization. jina-v5-omni-small is loaded through its own sentence-transformers module with its documented \texttt{Query:}/\texttt{Document:} prefixes and its retrieval adapter for all tasks, the setting that reproduces the published jina-v5-omni-nano score (\Jnanoall{} vs.\ 31.6).

\textbf{Source reproduction.} Our EmbeddingGemma~2 run reproduces its public MMTEB leaderboard entry (\TEGAllTask{} vs.\ \TEGLBTask{} Mean(Task) on all items). On MMEB-V2, the same official interface and prefixes give \EGoursAll{} against \EGpubAll{} published, although the harness reproduces both Qwen3-VL-Embedding models to 0.1 points. The gap is concentrated in a few instruction-sensitive tasks (\EGgapTasks); on the other 32 tasks the median absolute difference is \EGgapRest{} points. On MMEB-V2 we therefore compare MINI with the published source score as the primary reference and report our own source run alongside, under settings identical to MINI's. For WeMM-Embedding-9B, which the official code does not support, the evaluation code of our distillation pipeline (same queries, candidates and image-size limit; each teacher's own processor and prompt format) gives 80.3 against 81.9 published, mostly lost in retrieval (79.6 vs.\ 81.7) and grounding (90.1 vs.\ 95.6); it gives 80.1 for Qwen3-VL-Embedding-8B, and stage~0b cached its teacher embeddings with the same models and preprocessing.

\textbf{Decontamination.} Every test item of both benchmarks was checked against all recorded training sources of MINI, including the stages before stage~1. MMEB-V2 test images were matched by decoded-pixel and file SHA-256 and by dHash and pHash (Hamming distance $\le$4 and $\le$8, near-duplicates confirmed by thumbnail similarity and visual inspection), and query texts and gold targets by normalized exact match. A query is removed if its image, its image--question pair, its question text or its gold target occurs in training data. This removes \LFremoved{} of 36,000 queries (\LFpct\%), most of them (2,015, 84\%) traced to sub-stage (b) of stage~0, whose MMEB-train images come from the same image collections as several MMEB-V2 test sets; stage~1 contributes none and stage~2 five. MMTEB evaluation items were matched against all training text by normalized exact match and MinHash (5-gram shingles, Jaccard $\ge$0.8); no evaluation split was used for training, and the \TFnitems{} items found in \TFntasks{} tasks (texts that an evaluation split shares with the training split of a related dataset) are removed for all models. We report every score of our own runs on all items and on the decontaminated items (\emph{Decont.}); published scores cannot be decontaminated and are compared on all items. Decontamination covers MINI's own training data, not the teachers' training corpora; since the teachers only score our decontaminated training items, test items never reach the student through distillation, but knowledge the teachers acquired from benchmark data may still transfer indirectly.

\textbf{Uncertainty.} Differences between models are given with 95\% intervals from 10,000 resamples of tasks. The stage ablation, the 140-token comparison of MINI with the official release and its comparison with jina-v5-omni-small (\cref{sec:mmeb}) instead use 1,000 paired resamples of queries within each task, and the stage-0b controls (\cref{sec:stage0controls}) resample the 36 tasks, because the per-query predictions of the earlier two-teacher run are no longer available.

\section{Results}
\label{sec:results}
\begin{table*}[t]
\centering\small
\caption{\textbf{MMEB-V2 image results} (36 tasks, Hit@1). IND / OOD: the 20 in-distribution and 16 out-of-distribution tasks of VLM2Vec. Every column except \emph{Decont.} uses all 36,000 queries. \emph{Decont.}: our runs on the queries that remain after decontamination (\cref{sec:protocol}); published scores cannot be decontaminated. All our runs use 280 visual tokens except the official int4/int8 release ($^{\dagger}$), which is limited to 140, and jina-v5-omni-small, which uses its own resolution setting (256--1,280 visual tokens); both are measured under the same protocol as every other row of the table (\cref{sec:protocol}). Weights: size of the files a deployment stores; $\approx$: bf16 estimate. Published: copied from the cited reports; Ours: measured by us with the official evaluation code. Best below 2\,GB in \textbf{bold}.}
\label{tab:mmeb}
\setlength{\tabcolsep}{3.5pt}
\begin{tabular*}{\textwidth}{@{\extracolsep{\fill}}llrr cccc cc cc l@{}}
\toprule
 & & & & \multicolumn{4}{c}{Category} & \multicolumn{2}{c}{Split} & \multicolumn{2}{c}{Mean} & \\
\cmidrule(lr){5-8}\cmidrule(lr){9-10}\cmidrule(lr){11-12}
Role & Model & Params & Weights & CLS & QA & RET & GD & IND & OOD & All & Decont. & Source \\
\# of tasks & & & & 10 & 10 & 12 & 4 & 20 & 16 & 36 & 36 & \\
\midrule
This work & \textbf{WorldSeek-Embedding-Mini} & 0.44B & \textbf{196.2\,MB} & \textbf{62.3} & \textbf{47.5} & \textbf{66.1} & 74.1 & \textbf{62.7} & 58.4 & \textbf{60.8} & \textbf{60.8} & ours \\
\midrule
Source & EmbeddingGemma~2, bf16 & 0.44B & 877.6\,MB & 54.4 & 41.9 & 65.8 & \textbf{77.4} & 55.6 & \textbf{59.4} & 57.3 & -- & \cite{embgemma2} \\
 & \quad same, our run &  &  & 47.1 & 40.3 & 61.9 & 70.7 & 50.6 & 55.5 & 52.8 & 52.8 & ours \\
Same tier & EmbeddingGemma~2, official int4/int8$^{\dagger}$ & 0.44B & 387.7\,MB & 46.9 & 35.7 & 61.0 & 70.4 & 49.1 & 53.6 & 51.1 & 51.0 & ours \\
 & jina-v5-omni-nano & 0.31B & $\approx$0.6\,GB & 34.6 & 16.0 & 37.4 & 45.5 & -- & -- & 31.6 & -- & \cite{embgemma2} \\
 & jina-v5-omni-small & 0.92B & 1.89\,GB & 48.7 & 22.0 & 49.6 & 54.2 & 40.4 & 44.4 & 42.2 & 42.2 & ours \\
\midrule
Reference & VLM2Vec-V2 & 2B & $\approx$4\,GB & 62.9 & 56.3 & 69.5 & 77.3 & 68.8 & 59.9 & 64.9 & -- & \cite{vlm2vecv2} \\
 & Qwen3-VL-Embedding-2B & 2B & $\approx$4\,GB & 70.3 & 74.3 & 74.8 & 88.5 & -- & -- & 75.0 & -- & \cite{qwen3vlemb} \\
\midrule
Teacher & Qwen3-VL-Embedding-8B & 8B & 16.29\,GB & 74.2 & 81.1 & 80.2 & 92.3 & -- & -- & 80.1 & -- & \cite{qwen3vlemb} \\
 & WeMM-Embedding-9B & 9B & 18.82\,GB & 76.2 & 82.2 & 81.7 & 95.6 & -- & -- & 81.9 & -- & \cite{wemm} \\
\bottomrule
\end{tabular*}
\end{table*}

\subsection{Image: MMEB-V2}
\label{sec:mmeb}
\Cref{tab:mmeb} reports MMEB-V2. MINI reaches \textbf{\MiniAll} mean Hit@1, \DpubAll{} points above the published score of its bf16 source (\EGpubAll), with higher category means in classification (\DpubCLS), question answering (\DpubQA) and retrieval (\DpubRET), and a lower one in grounding (\DpubGD), the smallest category with four tasks. The gain is concentrated on the in-distribution tasks (\DpubIND), whose MMEB-train splits are distilled in stage~0 and again in stage~2 (\cref{tab:chain}); on the out-of-distribution tasks MINI is on par with the published source (\DpubOOD, 95\% CI \DpubOODCI). The 16 out-of-distribution tasks fall into two groups. For 11 of them (Place365, ImageNet-A, ImageNet-R, ObjectNet, Country211, VizWiz, GQA, Wiki-SS-NQ, RefCOCO, RefCOCO-Matching and Visual7W-Pointing), no training stage uses the benchmark's training split; this does not exclude related data: ImageNet-A and ImageNet-R share the classes of an MMEB-train classification split, GQA and Visual7W-Pointing draw on Visual Genome images, and RefCOCO and RefCOCO-Matching on COCO images, all of which enter training (\cref{sec:data}). On these 11 tasks MINI scores \StrictMini{} against \StrictPub{} published (\DstrictOOD). For the other five (OVEN, EDIS, FashionIQ, ScienceQA and TextVQA), stage~2 contains the benchmark's training split, and MINI is 2.8 points below the published source on them. Against our own source run under identical settings, the difference is \DoursLF{} points on the decontaminated items (95\% CI [\DoursLFlo, \DoursLFhi]; higher on \DoursLFwins{} of 36 tasks), and \DoursOODLF{} on the out-of-distribution tasks.

\textbf{Same tier.} The official int4/int8 release accepts at most 140 visual tokens, so we measure it and the bf16 source at that budget, and jina-v5-omni-small at its own resolution setting, all under the protocol of \cref{sec:protocol}; \cref{tab:mmeb} lists the release and jina-v5-omni-small, and \cref{tab:budget} the source at 140 tokens. On the decontaminated queries the release scores \EGqAll{} against \EGbfOneFourty{} for the bf16 source at the same budget, a difference of \EGqVsBfONE{} points (95\% CI \EGqVsBfONECI), so quantization costs less than half a point. Relative to the source's 280-token score the release differs by \LiteRtVsBftfd{} points (95\% CI \LiteRtVsBftfdCI), of which \BfBudgetTok{} come from the token budget (95\% CI \BfBudgetTokCI) and \EGqVsBfONE{} from quantization. At the same 140-token budget, again on the decontaminated queries, MINI is \MiniVsLiteRTdp{} points above the release (95\% CI \MiniVsLiteRTdpCI). At 280 tokens MINI is \MiniVsJinadp{} points above jina-v5-omni-small (\JsmallAll, 1.89\,GB; 95\% CI \MiniVsJinadpCI), a text-first model with much lower image scores. VLM2Vec-V2 remains \DvsVLM{} points higher at about 20$\times$ the storage, and the 2--9B Qwen3-VL and WeMM embedders remain 14--21 points higher.

\begin{figure*}[t]
\centering
\includegraphics[width=\textwidth]{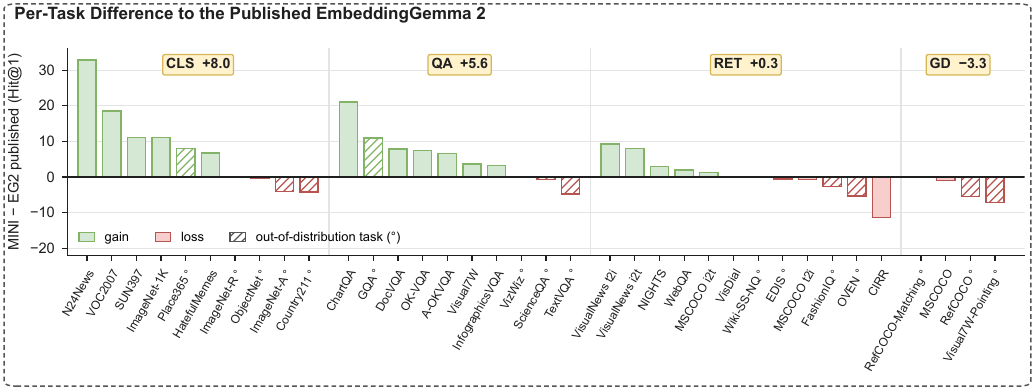}
\caption{\textbf{Per-task difference on MMEB-V2}: MINI minus the published EmbeddingGemma~2 score (Hit@1 points, all queries), sorted within each category; out-of-distribution tasks are hatched. Category means above each group.}
\label{fig:delta}
\end{figure*}

\textbf{Where the gains come from.} \Cref{fig:delta} breaks the difference to the source down by task. The largest gains are on \DtopA{} (\DtopAv), \DtopB{} (\DtopBv) and \DtopC{} (\DtopCv); \Dnlow{} of 36 tasks decrease, the largest decrease being \Dworst{} (\Dworstv).

\begin{table}[t]
\centering\small
\caption{\textbf{MMTEB} (MTEB(Multilingual, v2), 131 tasks): mean over tasks, over the nine task types and over the 18 retrieval tasks. Our runs: decontaminated items, with Mean(Task) on all items in the last column. Text-tower parameters. Row groups: source, same tier, reference, teacher. Published rows copied from the cited reports or leaderboard.}
\label{tab:mmteb}
\setlength{\tabcolsep}{3.2pt}
\begin{tabular*}{\columnwidth}{@{\extracolsep{\fill}}lrcccc@{}}
\toprule
 & & \multicolumn{3}{c}{Decont.} & All \\
\cmidrule(lr){3-5}\cmidrule(l){6-6}
Model & Params & Task & Type & Retr. & Task \\
\# of tasks & & 131 & 9 & 18 & 131 \\
\midrule
\textbf{MINI} (ours, 3/4-bit) & 0.27B & 57.8 & 50.7 & 60.4 & 57.9 \\
\midrule
EG2, bf16~\cite{embgemma2} & 0.27B & 61.4 & 53.8 & 60.8 & -- \\
\quad public leaderboard~\cite{mmteb} & & -- & -- & -- & 60.5 \\
\quad same, our run & & 60.5 & 52.8 & 60.5 & 60.5 \\
\midrule
EG2, official Q4\_0~\cite{embgemma2} & 0.27B & 61.0 & 53.5 & -- & -- \\
jina-v5-omni-nano~\cite{jinaomni} & 0.24B & 65.5 & 57.7 & 63.3 & -- \\
jina-v5-omni-small~\cite{jinaomni} & 0.68B & 67.0 & 58.9 & 64.9 & -- \\
\midrule
BGE-M3~\cite{bgem3} & 0.57B & 59.6 & 52.2 & 54.6 & -- \\
mE5-large-instruct~\cite{me5} & 0.56B & 63.2 & 55.1 & 57.1 & -- \\
Qwen3-Embedding-0.6B~\cite{qwen3emb} & 0.6B & 64.3 & 56.0 & 64.6 & -- \\
Qwen3-VL-Emb.-2B~\cite{qwen3vlemb} & 2B & 63.9 & 55.8 & 67.1 & -- \\
\midrule
Qwen3-VL-Emb.-8B~\cite{qwen3vlemb} & 8B & 67.9 & 58.9 & 69.4 & -- \\
\bottomrule
\end{tabular*}
\end{table}

\subsection{Text: MMTEB}
\label{sec:mmteb}
\begin{figure}[t]
\centering
\includegraphics[width=\columnwidth]{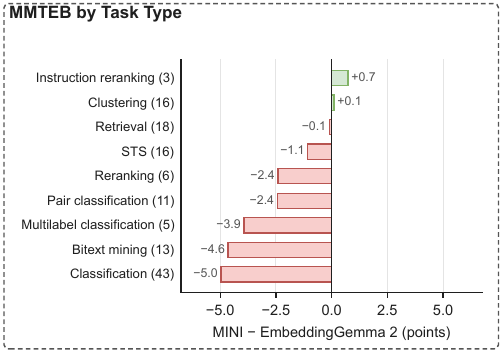}
\caption{\textbf{MMTEB by task type}: MINI minus EmbeddingGemma~2 under the same recipe (decontaminated items); number of tasks in parentheses.}
\label{fig:types}
\end{figure}

\Cref{tab:mmteb} reports MMTEB. MINI scores \TMiniTask{} Mean(Task), \TMiniType{} Mean(Type) and \TMiniRet{} on retrieval. Under the same recipe our source run scores \TEGTask, \TEGType{} and \TEGRet, so MINI is slightly lower in Mean(Task) (\TDiffTask, 95\% CI \TDiffCI) and Mean(Type) (\TDiffType); nevertheless, on retrieval it is \TRetWord{} (\TDiffRet). By task type (\cref{fig:types}), the largest decreases are in \TTypeWorstA{} (\TTypeWorstAv) and \TTypeWorstB{} (\TTypeWorstBv), and the only increases are in \TTypeBestA{} (\TTypeBestAv) and \TTypeBestB{} (\TTypeBestBv). This pattern follows the training mix: the distillation data are retrieval-style pairs with image-strong teachers and few translation pairs (English--Chinese only, in stage~0), and the 3-bit token-embedding table is shared by all languages.

\subsection{Size and efficiency}
\label{sec:efficiency}
\begin{table}[t]
\centering\small
\caption{\textbf{Storage, memory and latency.} GPU: otherwise idle, round-robin, median of 56 runs; memory: peak for one text query; texts of 128 tokens (batch 1 and 32), images of 280 visual tokens. CPU: one query; images at 126 visual tokens (a 140-token budget after the processor's 48-pixel alignment). ``='': same computation as the column to the left. The Triton runtime has no CPU kernels; \cref{sec:cpu} runs the packed codes on CPUs with ONNX Runtime.}
\label{tab:eff}
\setlength{\tabcolsep}{3pt}
\begin{tabular*}{\columnwidth}{@{\extracolsep{\fill}}lrrrr@{}}
\toprule
 & \multicolumn{2}{c}{MINI} & \multicolumn{2}{c}{EmbeddingGemma~2} \\
\cmidrule(lr){2-3}\cmidrule(l){4-5}
 & packed & bf16 & bf16 & int4/int8 \\
\midrule
Runtime & Triton & PyTorch & PyTorch & LiteRT-LM \\
Weights (MB) & \textbf{196.2} & 877.6 & 877.6 & 387.7 \\
\multicolumn{5}{@{}l}{\emph{GPU: RTX PRO 6000}} \\
\quad Memory (GB) & \textbf{0.27} & 0.91 & 0.91 & -- \\
\quad Text$\times$1 (ms) & 19.1 & 14.2 & 14.9 & -- \\
\quad Text$\times$32 (ms) & 89.2 & 19.3 & 19.1 & -- \\
\quad Image (ms) & 81.7 & 24.7 & 25.1 & -- \\
\multicolumn{5}{@{}l}{\emph{CPU: EPYC 9335, 16 threads}} \\
\quad Text (ms) & -- & 51.4 & = & 25.7 \\
\quad Image (ms) & -- & 280 & = & 479 \\
\bottomrule
\end{tabular*}
\end{table}

\Cref{tab:eff} compares storage, memory and encoding speed. MINI's weight file is \MiniSizeMB\,MB, 22\% of the bf16 source and \MiniVsLiteRT\% of the official int4/int8 release. \EffText

\section{Deployment}
\label{sec:deploy}
\subsection{GPU serving with vLLM}
\label{sec:vllm}
MINI is served by vLLM~\cite{vllm} (\Vversion{} for the measurements in this section; the released plugin is verified with 0.35.0) through its OpenAI-compatible embedding endpoint, with a model plugin that executes the packed 3/4-bit weights directly; text, image and image+text requests are supported. Over \VtxtN{} texts from 14 MMTEB tasks in many languages, the served embeddings match the sentence-transformers reference to a minimum cosine of \VtxtMin{} (mean \VtxtMean), and over \VimgN{} image and image+text inputs to a minimum of \VimgMin; the lowest image value stems from vLLM's image preprocessing and appears for the de-quantized weights as well (0.9967).

\begin{figure*}[t]
\centering
\includegraphics[width=\textwidth]{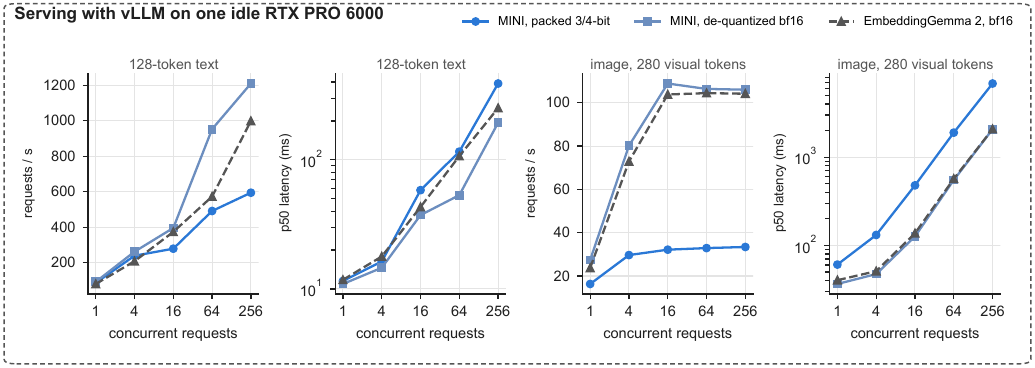}
\caption{\textbf{Serving MINI with vLLM.} Requests per second and median latency against the number of concurrent requests, for 128-token texts and single images with 280 visual tokens, on one RTX PRO 6000 with no other process; one request carries one input. At 256 concurrent text requests the GPU is less than 30\% busy and the API server limits throughput, so differences between the two bf16 models there, which perform the same computation, reflect server variance; image throughput is limited by the GPU.}
\label{fig:serving}
\end{figure*}

\Cref{fig:serving} shows throughput and median latency against the number of concurrent requests on \Vcond, each configuration measured in three separate runs (\Vrep{} shown; the packed 256-request text rate varies by \VpkSpread\% across runs). Text requests reach \VpkTxtCmax{} per second with the packed weights and \VdnTxtCmax{} with the de-quantized bf16 weights at 256 concurrent requests. At this load the GPU is less than 30\% busy, so the single API-server process bounds throughput, while the slower packed kernels still lengthen every batch and halve the packed rate. Image requests saturate the GPU: \VpkImgCmax{} per second packed against \VdnImgCmax{} de-quantized and \VegImgCmax{} for EmbeddingGemma~2, because our de-quantizing kernels are slower than dense GEMMs. Our first plugin compiled a new kernel for every batch shape that continuous batching produced and stalled for about \VrelStall\,s under load; passing the batch dimensions at run time removes the stalls with bit-identical outputs. Packed serving therefore trades throughput for less GPU memory held by the weights: vLLM reports 0.25\,GiB for the packed weights against 0.89\,GiB for the de-quantized bf16 weights at load time (3.5$\times$), the resident weight tensors measure 0.239 and 0.829\,GiB, and the weight files on disk are 0.18 and 0.82\,GiB. The packed weights occupy more memory than their file mainly because the plugin holds the 3-bit codes in 4-bit containers (+33\,MB) and de-quantizes the two vision position tables to bf16 at load time (+23\,MB); byte-wide zero points and a token-lookup table add 2\,MB. The engine process needs more than the weights in either case (1{,}070 and 1{,}766\,MiB after start-up, before any request), and \cref{tab:eff} reports a different quantity, the peak allocated memory of one text query. Until the low-bit kernels are tuned, the packed weights therefore suit storage- and memory-bound deployments better than throughput-bound ones.

\subsection{CPU inference with ONNX Runtime}
\label{sec:cpu}
For CPUs, MINI is exported to ONNX Runtime~\cite{onnxruntime}, whose 4-bit \texttt{MatMulNBits} operator takes the trained codes, scales and zero points of all 217 linear layers of the text model and all 112 of the vision tower unchanged, with the 3-bit codes in 4-bit slots; activations stay in fp32, inputs may hold up to 1{,}024 positions, and images are padded to a fixed 960$\times$672 canvas with 280 visual tokens. Against an fp32 reference of the trained codes, the export reaches a cosine of at least 0.99998 for texts of 2 to 1{,}024 positions and 0.99999 for three images. With four threads of an EPYC 9335 (ONNX Runtime 1.23.2; not comparable to the 16-thread CPU column of \cref{tab:eff}), it encodes a 128-token text in 91.5\,ms and a GQA image--question query in 2.01\,s, including tokenization and image preprocessing (mean of 16 queries after one warm-up). On GQA it scores 72.8, against 72.5 for the packed weights served by vLLM (74.0 and 73.5 decontaminated); its embeddings of the 6{,}850 candidate answers match vLLM's to a mean cosine of 0.99996, and those of the 1{,}000 image--question queries to 0.985, because vLLM keeps each image's aspect ratio instead of padding it to the canvas. These measurements use an earlier export of the same codes (225.4\,MB). The released graphs (224.7\,MB, \cref{sec:release}) were exported again from the released SafeTensors file; on CPU and with the CUDA provider of ONNX Runtime they answer the same 728 of the 1{,}000 GQA queries correctly, and on seven text and image inputs of 16 to 1{,}024 positions their embeddings match those of vLLM to a cosine of at least 0.99987.

\subsection{Android phones}
\label{sec:phone}
We ran MINI on seven Android phones with Snapdragon 8 Gen~2, 8 Gen~1, 888, 855 (two phones) and 845 and Dimensity 9000+ SoCs, using two runtimes. ONNX Runtime 1.29.0 with its QNN execution provider (2.8.0, QAIRT 2.52.0) runs two graphs on the Hexagon NPU: a text graph that keeps the trained codes, again with the 3-bit codes in 4-bit containers, but uses uint16 activations and a fixed length of 128 positions, and a vision graph for 480$\times$336 images (70 visual tokens) whose 112 linear layers keep their trained codes. The uint16 activation ranges of both graphs were calibrated on only three inputs each, three texts for the text graph and three images for the vision graph; the CPU performs the embedding lookup and the final normalization. llama.cpp~\cite{llamacpp} (b12774) with its Hexagon backend instead uses GGUF files re-quantized from the de-quantized weights, which are not MINI's trained codes, with up to 280 visual tokens; the Q3\_K/Q4\_K files are the released ones (\cref{sec:release}), except that the vision file stores its position table in fp32 instead of fp16 (+31.5\,MB, same values). \Cref{tab:phone} reports speed and Hit@1 on three MMEB-V2 image tasks for the two phones on which the NPU ran the full graphs.

\begin{table*}[t]
\centering\small
\caption{\textbf{MINI on two Android phones} (K60 Pro: Snapdragon 8 Gen~2; K50G: Snapdragon 8 Gen~1) and, for reference, on a GPU. ORT: ONNX Runtime with the QNN execution provider. Weights: \emph{trained}, MINI's 3/4-bit codes; \emph{fp vision}, trained codes for text and a floating-point vision graph on the phone's GPU; Q4\_0 and Q3\_K/Q4\_K, GGUF files re-quantized from the de-quantized weights. MB: model files; for ORT, 214.2\,MB = 127.4\,MB for the text graph with its weights + 86.8\,MB for the vision graph. Times are measured on the device, per text and per GQA image--question query ($^\dagger$per 960$\times$672 image). Hit@1 on all 1{,}000 queries of each task. ``='': same computation as the row above. Inputs and timing are described in \cref{sec:phone}.}
\label{tab:phone}
\setlength{\tabcolsep}{5pt}
\begin{tabular*}{\textwidth}{@{\extracolsep{\fill}}lllrrrrrrr@{}}
\toprule
 & & & & & \multicolumn{2}{c}{Time} & \multicolumn{3}{c}{Hit@1} \\
\cmidrule(lr){6-7}\cmidrule(l){8-10}
Device & Runtime, unit & Weights & MB & Visual tokens & Text (ms) & Image (s) & MSCOCO & GQA & A-OKVQA \\
\midrule
RTX PRO 6000 & vLLM, GPU & trained & 196.2 & 280 & 12 & 0.06 & 77.2 & 72.5 & 41.8 \\
\midrule
K60 Pro & ORT, NPU & trained & 214.2 & 70 & 90 & 0.51 & 77.0 & 69.4 & 24.5 \\
 & ORT, GPU+NPU & fp vision & 465.8 & 70 & = & 0.79 & = & 70.6 & -- \\
 & llama.cpp, NPU & Q4\_0 & 327.6 & ${\le}\,$280 & 39 & 0.83$^\dagger$ & 76.4 & 71.8 & -- \\
 & llama.cpp, NPU & Q3\_K/Q4\_K & 314.5 & ${\le}\,$280 & 42 & 0.84$^\dagger$ & 75.6 & 71.0 & -- \\
\midrule
K50G & ORT, NPU & trained & 214.2 & 70 & 101 & 0.70 & 77.0 & 69.8 & 24.2 \\
 & ORT, GPU+NPU & fp vision & 465.8 & 70 & = & 1.26 & = & 71.0 & -- \\
\bottomrule
\end{tabular*}
\end{table*}

\textbf{Inputs and timing.} ONNX Runtime times in \cref{tab:phone} run on the phone from the input tensors, tokenized and preprocessed on the host, to the normalized embedding; Text is the mean over the 1{,}000 MSCOCO caption queries, padded to 128 positions (21 tokens on average), and Image the mean over the 1{,}000 GQA image--question queries, including the text backbone. llama.cpp times come from a separate run with fixed inputs, a 128-token text and a 960$\times$672 image with 280 tokens, sent to its HTTP server on the phone itself, so they include request handling and image decoding. GPU times are local HTTP requests to vLLM with 128-token texts and GQA queries. MSCOCO is text-to-image retrieval with captions encoded on the device against an image index encoded on the server, by the fp32 de-quantized MINI for ONNX Runtime and by the same GGUF files for llama.cpp. For GQA and A-OKVQA, the queries are encoded on the device, and the candidate answers on the device for the rows with trained weights and on the server for the others. vLLM's scores differ slightly from those of the evaluation harness (77.0, 72.3 and 41.8, \cref{tab:pertask}).

\textbf{Short text queries keep their accuracy on the NPU.} On English caption queries of up to 128 tokens, a query takes 90 and 101\,ms on the two phones, and with these queries text-to-image retrieval on MSCOCO against a server-side image index scores 77.0 on both, against 77.2 when vLLM also encodes the queries. Given identical inputs, the NPU text backbone reproduces the same graph executed by ONNX Runtime on a CPU to a cosine of 0.998--0.999, below the 0.9997 and more of our other exports. The trained 3/4-bit codes thus tolerate the NPU's 16-bit activations on such queries, although these activation ranges come from only three calibration texts. All texts we encoded on the phones were short English captions and answers; longer and non-English texts remain untested, and texts beyond 128 tokens have to be truncated. The NPU text path also takes more memory than the CPU path: its peak PSS is 921 and 780\,MiB on the K60 Pro and K50G, against 245--272\,MiB for ONNX Runtime's CPU path with the same codes.

\textbf{Image encoding on the NPU does not yet keep its accuracy.} The NPU vision graph is the fastest image path, 0.51 and 0.70\,s per GQA query including the text backbone, but its outputs deviate from those of the same graph executed on a CPU: on three GQA inputs the cosine is only 0.66--0.70, and the norm is 1.7--1.8 times larger. With queries and candidate answers encoded on the phones, GQA drops from 72.5 to 69.4 and 69.8 and A-OKVQA from 41.8 to 24.5 and 24.2. Images encoded on their own suffer most: when the phones also encode the 1{,}002 MSCOCO candidate images, text-to-image retrieval with the same phone-encoded queries falls from 77.0 to 56.9 and 58.3. With vLLM encoding the images instead, these queries score 77.0 and 77.1 at 280 tokens and 75.7 on the phones' 480$\times$336 inputs at 70 tokens, so the 70-token input costs 1.3--1.4 points and the NPU vision graph a further 17 to 19. A floating-point vision graph on the phones' Adreno GPU raises GQA to 70.6 and 71.0 at 0.79 and 1.26\,s per query. A 960$\times$672 vision graph with 280 tokens did not finish compiling for the NPU within the 210\,s limit of our runs on the K60 Pro and failed with a memory-allocation error on the K50G; with the 480$\times$336 graph, creating the NPU sessions takes 31--61\,s for the text graph and 166--200\,s for both graphs.

\textbf{Other runtimes and phones.} llama.cpp's Hexagon backend keeps up to 280 visual tokens and reaches 71.8 (Q4\_0) and 71.0 (Q3\_K/Q4\_K) on GQA on the K60 Pro, at 0.83--0.84\,s per 960$\times$672 image. It is also faster for text, at 39 and 42\,ms per 128-token text against 90\,ms for the ONNX Runtime text graph, although its times include the HTTP request. For text queries on the phone, the advantage of the trained codes is thus accuracy (77.0 against 76.4 and 75.6 on MSCOCO) and size (127.4\,MB for the NPU text path against 178.1 and 173.9\,MB for the GGUF text files), not speed. We did not measure Google's LiteRT-LM release on the phones because its weights are gated on Hugging Face and the phone test setup had no access to them; \cref{tab:eff} measures it on a server CPU. On the other five phones the low-bit graphs did not run on the NPU: the Snapdragon 888 (HTP v68) rejects them with QNN error 1002, the Snapdragon 855 and 845 phones offer no NPU that the QNN execution provider can use and their NNAPI drivers reject the model, and the Dimensity phone falls back to the CPU. ONNX Runtime's CPU path with the trained codes runs on all seven phones at 0.32--0.96\,s per 128-position text with a peak of 245--272\,MiB PSS; a floating-point text graph on the Adreno GPU takes 0.12--0.17\,s on the Snapdragon 888 and newer and 3.3--4.4\,s, slower than the CPU, on the Snapdragon 855 and 845 phones.

\section{Ablations and Analysis}
\label{sec:analysis}
\subsection{Where the gain comes from}
\label{sec:ablation}
\begin{table*}[t]
\centering\small
\caption{\textbf{Where the gain comes from: MMEB-V2 after every training stage}, each checkpoint in its own storage format and evaluated under the protocol of \cref{sec:protocol}. All: all queries; Decont., IND, OOD: decontaminated queries. $\Delta$ source: difference to our bf16 EmbeddingGemma~2 run; $\Delta$ step: difference to the preceding checkpoint of the chain; both $\Delta$ columns refer to the decontaminated scores and can differ by 0.1 from differences of the rounded entries. For reference, the published EmbeddingGemma~2 scores are 57.3 (all), 55.6 (IND) and 59.4 (OOD).}
\label{tab:chain}
\setlength{\tabcolsep}{5pt}
\begin{tabular*}{\textwidth}{@{\extracolsep{\fill}}lcccccc@{}}
\toprule
Checkpoint & All & Decont. & IND & OOD & $\Delta$ source & $\Delta$ step \\
\midrule
EmbeddingGemma 2, bf16 (our run) & 52.8 & 52.8 & 50.7 & 55.4 & +0.0 & -- \\
\quad round-to-nearest into MINI's format & 47.3 & 47.3 & 44.9 & 50.3 & $-$5.5 & -- \\
\quad GPTQ into MINI's format & 49.1 & 49.1 & 47.6 & 51.0 & $-$3.7 & -- \\
Stage 0a: self-distillation on the grid & 52.0 & 52.0 & 51.5 & 52.5 & $-$0.8 & $-$0.8 \\
Stage 0b: two teachers, MMEB-train & 60.7 & 60.7 & 64.8 & 55.6 & +8.0 & +8.8 \\
Stage 0c: three-teacher warm-up & 60.6 & 60.5 & 63.4 & 56.9 & +7.8 & $-$0.2 \\
Stage 1: ranking distillation & 60.2 & 60.1 & 62.5 & 57.3 & +7.4 & $-$0.4 \\
Stage 2: corpus-scale distillation & 59.7 & 59.7 & 61.2 & 57.9 & +6.9 & $-$0.4 \\
\quad merge with stage-2 initialization & 60.3 & 60.3 & 62.1 & 58.2 & +7.6 & -- \\
\textbf{Stage 3: merge with stage 1 (MINI)} & 60.8 & 60.8 & 62.7 & 58.3 & +8.0 & +1.1 \\
\bottomrule
\end{tabular*}
\end{table*}

\Cref{tab:chain} evaluates every checkpoint on the way from EmbeddingGemma~2 to MINI under the same protocol. Three observations follow.

\textbf{Post-training quantization costs 3.7 to 5.5 points.} Rounding the source weights into MINI's format without training drops MMEB-V2 from \ChainEG{} to \ChainEGrtn{} (95\% CI \CtlRtnCI); GPTQ~\cite{gptq} with 512 calibration inputs from the stage-1 training sources recovers part of the loss (\ChainEGgptq), but remains 3.7 points below the source. Self-distillation from the bf16 source on the grid (stage~0a) recovers almost all of it (\ChainMthree), so for the bf16 source neither post-training method we tested matches training in the format; once stage~0 has placed the weights on the grid, the difference largely disappears (\cref{sec:controls}).

\textbf{Most of the gain arises when large teachers are distilled on MMEB-train.} Stage~0b, which distills WeMM-Embedding-9B and Qwen3-VL-Embedding-8B on the training splits of the 20 in-distribution tasks, raises the score from \ChainMthree{} to \ChainMfour, by 13.3 points on in-distribution and 3.2 points on out-of-distribution tasks. A teacher-free control at the same scale attributes \SzNoneGap{} of these 8.8 points to distilling the teachers (\cref{sec:stage0controls}). Every later stage keeps the overall score within about one point of this level.

\textbf{Later stages trade in-distribution specialization for generalization.} From stage~0b to MINI, the in-distribution mean falls from 64.8 to 62.7 while the out-of-distribution mean rises from 55.6 to 58.3, close to the published source (59.4), and the three later stages add multilingual, document and preference data that MMEB-train lacks. On the internal development set, which shares its distribution with the stage-2 data, all stage-2 checkpoints exceed stage~1 by about 3 points, but on MMEB-V2 stage~2 alone is below stage~1 (\AblSTwoD{} points). Its uniform merge with stage~1, MINI, is significantly above stage~1 (\AblMiniD{} points, 95\% CI [\AblMiniLo, \AblMiniHi]), whereas the merge with stage~2's own initialization is \AblInitWord{} (\AblInitD). Averaging the weights of the two parents keeps the out-of-distribution gains of stage~2 and recovers the in-distribution behaviour it had drifted away from; anchoring stage~2 to its initialization did not prevent this drift.

\textbf{The text-side gap is already present after stage~0b.} On MMTEB, MINI is \TDiffTaskAbs{} points below the source (\cref{tab:mmteb}). On the \ChainMfourMTEBN{} tasks that both runs complete, stage~0b differs from MINI by \ChainMfourMTEBvsMINI{} points (95\% CI \ChainMfourMTEBCI{}), and stage~1 differs from stage~0b by \ChainSoneVsSzb{} (95\% CI \ChainSoneVsSzbCI{}). The multilingual, document and preference data of the later stages therefore recover only about half a point of the text-side gap.

\subsection{Controls at stage 0b: the teachers and the grid}
\label{sec:stage0controls}
\begin{table}[t]
\centering\small
\caption{\textbf{Controls at stage-0b scale} (same initialization, seed, global batch, 12,000 updates and development-set checkpoint selection; the single-teacher run used 5 instead of 4 GPUs). One teacher: WeMM-Embedding-9B at weight 1, without Qwen3-VL-Embedding-8B; no teachers: InfoNCE only. All rows are evaluated in the 3/4-bit storage grid except the fp32 masters of the two-teacher checkpoint. MMEB-V2, decontaminated queries; $\Delta$: difference to the first row; Dev: development-set score at the selected update 4,000.}
\label{tab:stage0controls}
\setlength{\tabcolsep}{4pt}
\begin{tabular*}{\columnwidth}{@{\extracolsep{\fill}}lccccc@{}}
\toprule
 & \multicolumn{4}{c}{MMEB-V2} & \\
\cmidrule(lr){2-5}
Variant & All & IND & OOD & $\Delta$ & Dev \\
\midrule
Two teachers (stage 0b) & \SzMultiALL & \SzMultiIND & \SzMultiOOD & -- & 93.2 \\
\quad fp32 masters & \SzFpALL & \SzFpIND & \SzFpOOD & \SzFpVsMulti & -- \\
One teacher (WeMM-9B) & \SzSingleALL & \SzSingleIND & \SzSingleOOD & \SzSingleVsMulti & 93.1 \\
No teachers (InfoNCE) & \SzNoneALL & \SzNoneIND & \SzNoneOOD & \SzNoneVsMulti & 91.6 \\
\bottomrule
\end{tabular*}
\end{table}

Stage~0b contributes most of the MMEB-V2 gain, so we repeat it at the same scale with one change at a time (\cref{tab:stage0controls}). Distilling WeMM-Embedding-9B alone, without Qwen3-VL-Embedding-8B, scores \SzSingleALL{} against \SzMultiALL{} for the two-teacher recipe (higher on \SzSingleWins{} and lower on \SzSingleLosses{} of 36 tasks). Removing the second teacher therefore changes the score by \SzSingleVsMulti{} points (95\% CI \SzSingleVsMultiCI), so a single large teacher is sufficient at this stage. The single-teacher run used 5 instead of 4 GPUs at the same global batch, so its data order differs from that of the two-teacher run; the difference is of the same size as the seed-to-seed variation of stage~1 (\cref{tab:controls}). Both runs distill on MMEB-train; the next control separates the contribution of the teachers from that of the training data.

A third run keeps only the InfoNCE term, without teachers, and is otherwise identical to the two-teacher run, including its 4 GPUs. It scores \SzNoneALL{}, \SzNoneVsMultiAbs{} points below the two-teacher run (95\% CI \SzNoneVsMultiCI; lower on \SzNoneLosses{} of 36 tasks) and \SzNoneVsSingleAbs{} points below the single-teacher run. From the same stage-0a checkpoint (\cref{tab:chain}), contrastive training on MMEB-train alone raises the in-distribution mean from 51.5 to \SzNoneIND{} but lowers the out-of-distribution mean from 52.5 to \SzNoneOOD{}, whereas with the teachers both rise, to \SzMultiIND{} and \SzMultiOOD{}. Of the 8.8 points that stage~0b adds, contrastive training on the same data thus accounts for about 2.0 and distilling the teachers for the remaining \SzNoneGap{}, and without the teachers out-of-distribution tasks fall below their starting point. Because the ranking KL is computed against teacher similarities, this control removes the teachers together with their distillation loss, so the \SzNoneGap{} points measure the teachers as this recipe uses them; how a teacher is distilled, relationally or pointwise, is compared at stage-1 scale in \cref{tab:controls}. The shared hyperparameters, including 160 queries per update, are those of the distillation recipe and were not tuned for contrastive training alone; a separately tuned contrastive baseline, for example with larger batches~\cite{gradcache}, may close part of this gap. The development set that selects the stage-0b checkpoint (128 held-out queries from each of its 25 training streams, four candidates per query; the 20 MMEB-train tasks of \cref{tab:data} enter as 23 streams) shows much less of this: all three runs peak at update 4,000, and the teacher-free run is lower by only 1.66 points (91.6 against 93.2; 95\% CI [$-$2.44, $-$0.88] from resampling the 25 streams).

Evaluating the two-teacher checkpoint from its fp32 master weights, without quantization, scores \SzFpALL{}, \SzFpVsMulti{} points above the same checkpoint in its storage grid (95\% CI \SzFpVsMultiCI; higher on \SzFpWins{} and lower on \SzFpLosses{} of 36 tasks). The grid thus costs \SzFpGridLoss{} points at this stage, comparable to the grid loss of stage~1 (\cref{tab:controls}) and much smaller than the loss of rounding into the same format without training (\cref{tab:chain}). The MMEB-V2 intervals in this section are 36-task bootstraps, because the per-query predictions of the earlier two-teacher run are no longer on disk.

\subsection{Controls: training format and distillation target}
\label{sec:controls}
\begin{table}[t]
\centering\small
\caption{\textbf{Controls at stage-1 scale} (same initialization, data, teacher cache and 2,048 updates; the second-seed row repeats stage~1 with another seed, and the single-teacher rows change the distillation loss and the teacher set). MMEB-V2, decontaminated queries; $\Delta$: difference to stage~1.}
\label{tab:controls}
\setlength{\tabcolsep}{4pt}
\begin{tabular*}{\columnwidth}{@{\extracolsep{\fill}}lcccc@{}}
\toprule
Variant & All & IND & OOD & $\Delta$ \\
\midrule
Stage 1 (QAT on the grid) & 60.1 & 62.5 & 57.3 & -- \\
\quad its masters, unquantized & 61.8 & 63.8 & 59.2 & +1.7 \\
\quad second seed & 60.3 & 62.4 & 57.6 & +0.1 \\
\midrule
Full-precision training (bf16) & 61.7 & 63.6 & 59.4 & +1.6 \\
\quad then round-to-nearest & 59.4 & 61.4 & 56.8 & $-$0.8 \\
\quad then GPTQ & 59.8 & 61.7 & 57.6 & $-$0.3 \\
\midrule
Source teacher only, relational & 60.4 & 62.7 & 57.5 & +0.3 \\
Source teacher only, pointwise & 57.6 & 60.6 & 53.9 & $-$2.5 \\
\bottomrule
\end{tabular*}
\end{table}

\Cref{tab:controls} repeats stage~1 at identical scale with one change at a time. \CtlText

\subsection{How far below 4 bits?}
\label{sec:bits}
\begin{table}[t]
\centering\small
\caption{\textbf{Bit-width sweep} on MINI's merged masters (trained for the mixed format), rounded to each format without further training. MB: weight file from the format's byte ledger; Bits: bits per parameter, including scales, zero points and bf16 tensors. MMEB-V2, decontaminated queries.}
\label{tab:bits}
\setlength{\tabcolsep}{3.5pt}
\begin{tabular*}{\columnwidth}{@{\extracolsep{\fill}}lrrcccr@{}}
\toprule
Format & MB & Bits & All & IND & OOD & $\Delta$ \\
\midrule
Masters, bf16 & 877.6 & 16.00 & 62.3 & 63.9 & 60.2 & +1.5 \\
All 4-bit & 228.9 & 4.17 & 61.3 & 62.9 & 59.3 & +0.5 \\
\textbf{MINI (mixed 3/4)} & \textbf{196.2} & \textbf{3.58} & \textbf{60.8} & \textbf{62.7} & \textbf{58.3} & -- \\
All FFN 3-bit & 188.5 & 3.44 & 59.7 & 61.9 & 57.0 & $-$1.0 \\
All 3-bit & 176.2 & 3.21 & 55.2 & 57.3 & 52.6 & $-$5.6 \\
Text FFN 1--12 2-bit & 191.4 & 3.49 & 50.0 & 49.7 & 50.2 & $-$10.8 \\
\bottomrule
\end{tabular*}
\end{table}

\BitsText

\subsection{Recipe components}
\label{sec:components}
Stage~1 combines plain multi-teacher distillation with three refinements: batches built from teacher neighbourhoods, false negatives excluded by all teachers jointly, and teacher weights that adapt to each teacher's accuracy. A matched control without the three refinements (same data, steps, seed and initialization) reaches the same development-set accuracy (+0.12 points), so these refinements show no measurable gain on the development set; their effect on MMEB-V2 was not measured. The packed release reproduces the evaluated embeddings to a mean cosine of \ParityMean{} (\cref{sec:efficiency}), so storage adds no error beyond the trained grid; on \SpotN{} MMTEB tasks, encoding with the packed weights instead of the evaluated bf16 weights in the same harness changes the task score by at most \SpotMaxAbs{} points. The remaining gap to the 2--9B models is more likely due to capacity and input resolution than to storage.

\subsection{Visual-token budget}
\label{sec:budget}
\begin{table}[t]
\centering\small
\caption{\textbf{Visual-token budget on the full MMEB-V2 benchmark} (36 tasks, decontaminated queries, same protocol as \cref{tab:mmeb}). Tokens: maximum visual tokens per image; $\Delta$: difference to the same model at 280 tokens. Every budget is a hard cap on the vision tower's soft tokens; the measured mean is lower because short prompts and small images request fewer.}
\label{tab:budget}
\setlength{\tabcolsep}{5pt}
\begin{tabular*}{\columnwidth}{@{\extracolsep{\fill}}lccccc@{}}
\toprule
Model & Tokens & All & IND & OOD & $\Delta$ \\
\midrule
MINI & 280 & 60.8 & 62.7 & 58.3 & -- \\
 & 140 & 58.7 & 60.6 & 56.4 & $-$2.0 \\
 & 70 & 55.3 & 57.5 & 52.5 & $-$5.5 \\
 & 64 & 54.9 & 57.0 & 52.1 & $-$5.9 \\
EmbeddingGemma~2 & 280 & 52.8 & 50.7 & 55.4 & -- \\
 & 140 & 51.4 & 49.4 & 54.0 & $-$1.4 \\
\bottomrule
\end{tabular*}
\end{table}

\BudgetText

\section{Release and Usage}
\label{sec:release}
MINI is released on Hugging Face, ModelScope and GitHub (links on the title page) under the Apache~2.0 license of its source model, whose model card further requires deployments to follow the Gemma Prohibited Use Policy; the same requirement applies to MINI. The two teachers, which contribute only training signals, are both released under Apache~2.0; for WeMM-Embedding-9B, its third-party components remain under their respective original terms. The repository holds four packages, each with its tokenizer, configuration and inference scripts. Two keep the trained codes unchanged: the packed 3/4-bit SafeTensors file (196.2\,MB) with the vLLM plugin and the Triton runtime, which need a CUDA GPU (\cref{sec:vllm}), and ONNX graphs for CPUs (224.7\,MB, \cref{sec:cpu}), which also run on NVIDIA GPUs through the CUDA provider of ONNX Runtime and on other GPUs through DirectML on Windows. The other two are adapted to their runtimes. The Android package for the Hexagon NPU of Snapdragon phones (\cref{sec:phone}) holds a text graph (127.4\,MB with its weights) and a vision graph (86.8\,MB) that keep the trained codes but quantize activations; the text graph keeps MINI's accuracy on short queries, the vision graph does not (\cref{tab:phone}). GGUF files for llama.cpp (283.0\,MB) are re-quantized from the de-quantized weights to mixed Q3\_K/Q4\_K and are therefore not the trained codes; on the GPU they score 71.6, 75.5 and 39.0 on GQA, MSCOCO text-to-image retrieval and A-OKVQA, against 72.5, 77.2 and 41.8 for the packed weights. \Cref{tab:release} separates the size of each package from the memory measured when running it; 196.2\,MB is the stored weight file, not the memory of a running service.

\begin{table}[t]
\centering\small
\caption{\textbf{Released packages.} MB: files on disk. Input: maximum text positions (GGUF: context length set at launch; the NPU vision graph takes 480$\times$336 images). Memory: vLLM engine process after start-up and peak PSS of the NPU text path; ``--'': not measured.}
\label{tab:release}
\setlength{\tabcolsep}{4pt}
\begin{tabular*}{\columnwidth}{@{\extracolsep{\fill}}lrrr@{}}
\toprule
Package & MB & Input & Memory \\
\midrule
SafeTensors (vLLM, GPU) & 196.2 & 8,192 & 1,070\,MiB \\
ONNX (CPU, GPU) & 224.7 & 1,024 & -- \\
ONNX-QNN text (NPU) & 127.4 & 128 & 780--921\,MiB \\
ONNX-QNN vision (NPU) & 86.8 & -- & -- \\
GGUF (llama.cpp) & 283.0 & \texttt{-c} & -- \\
\bottomrule
\end{tabular*}
\end{table}

To serve the SafeTensors package with vLLM on an NVIDIA GPU, its bundled vLLM plugin, which reads the packed codes, is installed once into the vLLM environment (first command below); the ONNX and GGUF packages do not need it. The served endpoint does not add prompts: queries take the prefix \texttt{task: search result | query:} and documents \texttt{title: none | text:} (\cref{sec:protocol}), and images are passed without a prefix:
\par\smallskip
\noindent\begin{minipage}{\columnwidth}
\footnotesize
\begin{verbatim}
pip install --no-deps ./WorldSeek-Embedding-Mini
VLLM_PLUGINS=worldseek_mini vllm serve \
  ./WorldSeek-Embedding-Mini --runner pooling \
  --served-model-name worldseek-embedding-mini \
  --dtype bfloat16 \
  --pooler-config '{"seq_pooling_type": "MEAN",
                    "use_activation": true}'
\end{verbatim}
\end{minipage}
\par\medskip
\begin{footnotesize}
\begin{verbatim}
import base64, requests

API = "http://127.0.0.1:8000/v1/embeddings"

def embed(**request):
    body = {"model": "worldseek-embedding-mini",
        "encoding_format": "float", **request}
    r = requests.post(API, json=body)
    return r.json()["data"][0]["embedding"]

q = embed(input="task: search result | query: "
                "a cat lying on a keyboard")
raw = open("cat.jpg", "rb").read()
url = ("data:image/jpeg;base64,"
       + base64.b64encode(raw).decode())
img = {"type": "image_url",
       "image_url": {"url": url}}
msg = {"role": "user", "content": [img]}
v = embed(messages=[msg],
          add_special_tokens=True)
print(sum(a * b for a, b in zip(q, v)))
\end{verbatim}
\end{footnotesize}
\noindent Both vectors are L2-normalized, so their dot product is the cosine similarity. We ran this example with vLLM 0.35.0 on an RTX PRO 6000; on a GPU shared with other processes, \texttt{-{}-gpu-memory-utilization} has to be lowered, and where the default FlashAttention kernels do not run on the installed driver, \texttt{-{}-attention-backend TRITON\_ATTN} selects the Triton backend. The served embeddings match our evaluation encoder to a minimum cosine of \VtxtMin{} on texts and \VimgMin{} on images (\cref{sec:vllm}). On CPUs, \texttt{embed.py} in the ONNX package encodes the same inputs from the command line.

\section{Conclusion and Future Work}
\label{sec:conclusion}
We introduced grid-native distillation, which trains an encoder directly in its deployment format, distills the in-batch similarity rankings of much larger teachers, and merges training stages by averaging full-precision master weights, and we presented its first instantiation, MINI, a text--image embedder that stores the EmbeddingGemma~2 architecture in \MiniSizeMB\,MB and, through quantization-aware distillation of two large teachers on the MMEB training split, followed by corpus-scale online distillation and a training-free merge, exceeds the published image score of its 4.5$\times$ larger bf16 source by 3.5 points. Most of the gain arises in stage~0b, which distills large teachers on the MMEB training split, so it is concentrated on in-distribution image tasks; with the same recipe but without the teachers, this stage gains 2.0 instead of 8.8 points and lowers the out-of-distribution mean. The later stages and the merge keep the gain while lifting out-of-distribution tasks back to the level of the source. MINI's multilingual text quality is slightly below that of its source.
Beyond this model, the recipe may carry over to other encoders that must fit a fixed storage or memory budget, such as text-only and code embedders, rerankers, and speech and video encoders. We have validated it on one architecture and one modality pair only, and testing it on others is the most important next step.
Three further directions follow directly. First, out-of-distribution image tasks and bitext and classification text tasks call for teachers and data that cover them, for example translation pairs and classification-style targets. Second, stage~2 used 0.74\% of its 429M-row catalogue with one seed; longer and repeated runs, combined with merging, are the most direct route to further gains. Third, the packed kernels reduce memory but not yet latency, and on phone NPUs only short text queries keep their accuracy; tuned low-bit GPU kernels, a vision graph that the NPU executes as faithfully as the text graph, NPU support on older SoCs, and the video and visual-document parts of MMEB-V2 are left for future work.
The model weights are released on Hugging Face, ModelScope and GitHub in all four formats with their inference code; per-task scores are listed in \cref{sec:pertask}.

{\small\raggedright

}

\begin{table*}[t]
\centering\footnotesize
\caption{\textbf{MMEB-V2 per-task Hit@1} for every model we ran, and the published EmbeddingGemma~2 scores. dec.: decontaminated queries. OOD tasks marked with $\circ$.}
\label{tab:pertask}
\setlength{\tabcolsep}{4pt}
\begin{tabular*}{\textwidth}{@{\extracolsep{\fill}}llrrrrrrr@{}}
\toprule
Cat. & Task & MINI & MINI dec. & EG2 pub. & EG2 ours & EG2 ours dec. & EG2 int4/8, 140 tok. & jina-small \\
\midrule
CLS & ImageNet-1K & 76.1 & 76.1 & 65.0 & 61.9 & 61.9 & 58.6 & 48.6 \\
 & N24News & 70.9 & 70.9 & 38.1 & 25.7 & 25.7 & 27.4 & 34.2 \\
 & HatefulMemes & 58.1 & 58.1 & 51.4 & 48.4 & 48.4 & 50.5 & 50.6 \\
 & VOC2007 & 93.7 & 93.7 & 75.2 & 69.5 & 69.5 & 77.5 & 76.4 \\
 & SUN397 & 78.6 & 77.8 & 67.5 & 47.1 & 46.6 & 54.8 & 61.5 \\
 & Place365$^\circ$ & 43.3 & 43.3 & 35.3 & 30.9 & 30.9 & 30.7 & 37.2 \\
 & ImageNet-A$^\circ$ & 35.8 & 35.8 & 39.8 & 28.9 & 28.9 & 20.8 & 21.3 \\
 & ImageNet-R$^\circ$ & 87.3 & 87.3 & 87.4 & 88.8 & 88.8 & 84.9 & 84.6 \\
 & ObjectNet$^\circ$ & 65.1 & 65.1 & 65.5 & 55.2 & 55.2 & 50.1 & 63.7 \\
 & Country211$^\circ$ & 14.3 & 14.3 & 18.5 & 14.7 & 14.7 & 13.6 & 8.5 \\
\midrule
QA & OK-VQA & 50.9 & 50.8 & 43.4 & 39.9 & 40.5 & 36.9 & 15.0 \\
 & A-OKVQA & 41.8 & 42.6 & 35.2 & 32.0 & 31.8 & 23.5 & 9.8 \\
 & DocVQA & 59.4 & 59.5 & 51.5 & 50.7 & 50.8 & 37.7 & 37.2 \\
 & InfographicsVQA & 26.0 & 25.9 & 22.7 & 19.4 & 19.4 & 14.7 & 11.2 \\
 & ChartQA & 40.0 & 40.0 & 18.9 & 20.6 & 20.9 & 16.2 & 10.9 \\
 & Visual7W & 42.1 & 41.7 & 38.5 & 30.6 & 30.9 & 27.2 & 10.4 \\
 & ScienceQA$^\circ$ & 26.2 & 26.1 & 26.9 & 24.5 & 24.6 & 24.4 & 25.4 \\
 & VizWiz$^\circ$ & 46.6 & 46.5 & 46.4 & 47.0 & 46.9 & 44.8 & 39.9 \\
 & GQA$^\circ$ & 72.3 & 73.4 & 61.4 & 67.7 & 68.3 & 68.7 & 16.3 \\
 & TextVQA$^\circ$ & 69.3 & 69.2 & 74.1 & 70.7 & 70.6 & 62.6 & 43.4 \\
\midrule
RET & VisDial & 76.7 & 76.5 & 76.5 & 65.8 & 65.7 & 63.9 & 51.2 \\
 & CIRR & 28.8 & 28.9 & 40.1 & 26.2 & 26.4 & 26.2 & 8.2 \\
 & VisualNews t2i & 67.8 & 68.0 & 58.5 & 63.3 & 63.6 & 60.5 & 51.5 \\
 & VisualNews i2t & 68.0 & 68.1 & 60.0 & 58.6 & 58.9 & 57.6 & 47.8 \\
 & MSCOCO t2i & 77.0 & 77.3 & 77.7 & 73.3 & 71.8 & 73.1 & 67.6 \\
 & MSCOCO i2t & 74.0 & 74.4 & 72.8 & 66.7 & 67.5 & 65.1 & 61.8 \\
 & NIGHTS & 69.7 & 69.7 & 66.7 & 67.5 & 67.5 & 68.1 & 65.7 \\
 & WebQA & 91.7 & 91.7 & 89.7 & 90.4 & 90.4 & 89.1 & 49.8 \\
 & FashionIQ$^\circ$ & 25.3 & 25.3 & 27.9 & 25.2 & 25.2 & 25.4 & 2.2 \\
 & Wiki-SS-NQ$^\circ$ & 71.5 & 71.5 & 71.4 & 72.2 & 72.2 & 66.7 & 74.8 \\
 & OVEN$^\circ$ & 62.7 & 62.7 & 68.0 & 66.1 & 66.1 & 66.1 & 52.3 \\
 & EDIS$^\circ$ & 80.1 & 80.1 & 80.7 & 67.5 & 67.6 & 70.0 & 62.6 \\
\midrule
GD & MSCOCO & 62.3 & 63.1 & 63.2 & 54.5 & 55.1 & 53.5 & 38.4 \\
 & RefCOCO$^\circ$ & 77.4 & 77.3 & 82.9 & 73.9 & 73.8 & 74.9 & 58.6 \\
 & RefCOCO-Matching$^\circ$ & 72.6 & 71.5 & 72.4 & 73.3 & 72.6 & 72.7 & 64.4 \\
 & Visual7W-Pointing$^\circ$ & 83.9 & 83.2 & 91.0 & 81.0 & 80.2 & 80.4 & 55.2 \\
\midrule
& IND mean & 62.7 & 62.7 & 55.6 & 50.6 & 50.7 & 49.1 & 40.4 \\
& OOD mean & 58.4 & 58.3 & 59.4 & 55.5 & 55.4 & 53.6 & 44.4 \\
& Overall & 60.8 & 60.8 & 57.3 & 52.8 & 52.8 & 51.1 & 42.2 \\
\bottomrule
\end{tabular*}
\end{table*}
\appendix
\crefalias{section}{appendix}
\section{Architecture details}
\label{sec:archdetails}
\textbf{Image path.} Each $16{\times}16$ patch is projected to 768 dimensions and receives the sum of horizontal and vertical position embeddings. Sixteen full-attention vision layers with 2-D axial rotary position encoding follow. $3{\times}3$ mean pooling, a scale-free RMS normalization and a $768{\to}512$ projection produce $N_v$ vectors that replace the image placeholders in the text sequence.

\textbf{Text encoder.} Token embeddings are scaled by $\sqrt{512}$; inserting the image vectors gives $E\in\mathbb{R}^{L\times512}$. A per-layer embedding (PLE) tensor
\begin{equation}
P=\mathrm{RMSNorm}\big(\mathrm{reshape}(E W_P\cdot 512^{-1/2})\big)\in\mathbb{R}^{L\times24\times512}
\end{equation}
supplies the slice $p_\ell$ to layer $\ell$, which performs three residual updates with RMS normalizations $N_1,\dots,N_5$ and a per-layer scalar $\lambda_\ell$:
\begin{align}
u_\ell &= h_\ell + N_2\big(\mathrm{Attn}(N_1(h_\ell))\big),\\
v_\ell &= u_\ell + N_4\big(W_{d}[\mathrm{GELU}(W_{g}N_3(u_\ell))\odot W_{u}N_3(u_\ell)]\big),\\
h_{\ell+1} &= \lambda_\ell\big(v_\ell + N_5(W_{o}[\mathrm{GELU}(W_{i}v_\ell)\odot p_\ell])\big).
\end{align}
A final normalization and a $512{\to}768$ projection act on every token; the embedding is the L2-normalized mean over valid tokens, $e=\bar z/\lVert\bar z\rVert_2\in\mathbb{R}^{768}$.

\section{Per-task results}
\label{sec:pertask}
\Cref{tab:pertask} lists MMEB-V2 Hit@1 for every task and every model we ran, and \cref{tab:types} the MMTEB task-type means.

\begin{table}[t]
\centering\footnotesize
\caption{\textbf{MMTEB task-type means} (decontaminated items), MINI and EmbeddingGemma~2 under the same recipe. Instruction reranking (Core17, News21 and Robust04 instruction retrieval) is scored by p-MRR, the change in ranking when the instruction is added, which is negative when the instruction hurts and near 0 when it is ignored.}
\label{tab:types}
\begin{tabular*}{\linewidth}{@{\extracolsep{\fill}}lrrrr@{}}
\toprule
Type & Tasks & MINI & EG2 (ours) & $\Delta$ \\
\midrule
Bitext mining & 13 & 60.8 & 65.5 & $-$4.6 \\
Classification & 43 & 57.3 & 62.3 & $-$5.0 \\
Clustering & 16 & 48.1 & 48.0 & +0.1 \\
Instruction reranking & 3 & 0.0 & $-$0.7 & +0.7 \\
Multilabel classification & 5 & 21.3 & 25.2 & $-$3.9 \\
Pair classification & 11 & 76.2 & 78.6 & $-$2.4 \\
Reranking & 6 & 59.3 & 61.7 & $-$2.4 \\
Retrieval & 18 & 60.4 & 60.5 & $-$0.1 \\
STS & 16 & 72.8 & 73.9 & $-$1.1 \\
\bottomrule
\end{tabular*}
\end{table}

\end{document}